\documentclass{article}

\usepackage{microtype}
\usepackage{graphicx}
\usepackage{subcaption}
\usepackage{booktabs}

\usepackage{hyperref}

\usepackage[preprint]{icml2026}

\usepackage{amsmath}
\usepackage{amssymb}
\usepackage{mathtools}
\usepackage{amsthm}
\usepackage[capitalize,noabbrev]{cleveref}

\theoremstyle{plain}

\crefname{proposition}{Proposition}{Propositions}
\theoremstyle{definition}

\icmltitlerunning{DeltaLoop: Controlling Residual Writes in Looped Transformers}

\begin{document}

\twocolumn[
  \icmltitle{DeltaLoop: Controlling Residual Writes in Looped Transformers}

  \begin{center}
    \vskip -0.10in
    {\normalsize\bfseries
      Yunkai Chai\textsuperscript{1,2,*},\quad
      Jiasong Han\textsuperscript{3,*},\quad
      Tong Zhu\textsuperscript{2,\dag},\quad
      Dehong Zheng\textsuperscript{4,2},\quad
      Xuyang Hu\textsuperscript{2},\quad
      Zhe Xu\textsuperscript{2},\par
      \vskip 2pt
      Zefeng He\textsuperscript{1,2},\quad
      Xiaoyang Chen\textsuperscript{5,2},\quad
      Xinyu Zhang\textsuperscript{4},\quad
      Yafu Li\textsuperscript{2},\quad
      Yun Luo\textsuperscript{2},\quad
      Yu Cheng\textsuperscript{6,\dag}}\par
    \vskip 4pt
    {\small
      \textsuperscript{1}Shanghai Jiao Tong University \qquad
      \textsuperscript{2}Shanghai AI Laboratory \qquad
      \textsuperscript{3}Tsinghua University\par
      \vskip 1pt
      \textsuperscript{4}Fudan University \qquad
      \textsuperscript{5}University of Science and Technology of China \qquad
      \textsuperscript{6}Nanyang Technological University}\par
    \vskip 2pt
    {\footnotesize
      \texttt{chaiyunkai@sjtu.edu.cn}, \quad \texttt{hanjs22@mails.tsinghua.edu.cn},\par
      \vskip 0.5pt
      \texttt{zhutong@pjlab.org.cn}, \quad \texttt{yu.cheng@ntu.edu.sg}}\par
    \vskip 2pt
    {\footnotesize
      \textsuperscript{*}Equal contribution. \qquad \textsuperscript{\dag}Corresponding authors.}
  \end{center}

  \icmlkeywords{Looped Transformers, Parameter Reuse, Attention Residuals, Write Control, DeltaLoop}

  \vskip 0.04in
]
\makeatletter\global\icml@noticeprintedtrue\makeatother

\begin{abstract}
Looped Transformers increase effective depth without adding parameters by reusing the same layers across multiple passes over a shared residual stream.
Recent residual designs allow layers to selectively \emph{read} earlier representations, yet leave the direction and magnitude of the updates they \emph{write} unconstrained.
Under weight sharing, we find that repeated passes through the same attention layers produce highly aligned updates.
When combined with selective residual routing, these updates exhibit severe norm spikes and directional collapse across unrelated inputs.
To address this, we introduce \textbf{DeltaLoop}, a looped Transformer that pairs single-stream depth routing with lightweight write control ($<0.1\%$ extra parameters).
Before each shared output projection, it normalizes the attention context, softly erases overlap with the previous pass, and applies a bounded gate conditioned on per-head norms.
Across IsoFLOPs scaling experiments, DeltaLoop consistently outperforms standard looped and multi-stream residual baselines, matches a $1.5\times$-compute standard looped model, and improves downstream accuracy.
Its write control also benefits standard additive loops on its own and extends DeltaLoop reliably to deeper loops and block-level routing.
\end{abstract}

\section{Introduction}
\label{sec:intro}

Looped Transformers deepen computation without adding parameters by reusing a shared stack of layers across multiple passes \citep{dehghani2019universal,lan2020albert,giannou2023looped,yang2024looped}. This design has improved latent reasoning and compute-matched language modeling \citep{saunshi2025reasoning,geiping2025scaling,bae2025relaxed,bae2025mor,zhu2025scaling}. For parameter reuse to scale effectively, however, each pass must perform new computation rather than repeat earlier updates. In standard Pre-Norm additive residuals, $h \leftarrow h + f_\theta(\mathrm{RMSNorm}(h))$, summing every pass into one state drives norm growth and dilutes earlier representations \citep{he2016identity,xiong2020layernorm,sun2025curse,kim2025periln}.

\begin{figure*}[t]
\centering
\includegraphics[width=\textwidth]{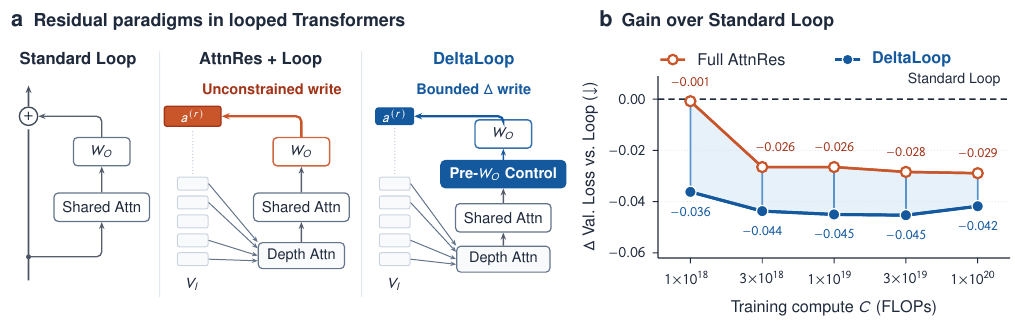}
\vskip -0.05in
\caption{Looped residual paradigms (\textbf{a}) and compute-optimal $\Delta\text{Val.\ Loss}$ vs.\ Standard Loop (\textbf{b}; \cref{fig:scaling}).}
\label{fig:overview}
\vskip -0.05in
\end{figure*}

Recent cross-layer residual architectures, including Hyper-Connections \citep{zhu2025hyperconnections,xie2025mhc} and Attention Residuals (AttnRes) \citep{chen2026attnres,li2026loopattnres,yao2026arloop}, replace fixed summation with learned or selective aggregation across depth. Such selective access is particularly appealing for looped Transformers, as it lets later passes retrieve earlier intermediate representations directly. Under weight sharing, however, we find that these gains can diminish or even reverse. Across five compute budgets, Full AttnRes improves over Standard Loop at the compute-optimal frontier, yet consistently falls behind on the largest model tested at each budget (\cref{fig:scaling}a). Its block-level variant suffers substantial performance degradation, while its advantage narrows at deeper recurrence (\cref{fig:block,fig:depth}).

To understand this behavior, we examine what shared layers write into the residual stream (\cref{fig:overview}a). We find that successive passes through the same attention block produce strongly aligned updates. Under Full AttnRes, the same shared blocks exhibit recurring spikes in output magnitude and pronounced directional alignment even across unrelated documents. These anomalies are accompanied by a substantial reduction in the effective rank of shared attention output projections $W_O$, while the corresponding FFN projections preserve their effective rank (\cref{tab:write_diag}). These observations reveal a \textbf{residual write bottleneck}: selective routing governs how layers \emph{read} earlier representations, yet does not explicitly regulate the direction and magnitude of the updates that shared attention layers \emph{write}.

We introduce \textbf{DeltaLoop}, a looped Transformer that pairs single-stream depth routing with lightweight pre-$W_O$ write control ($<0.1\%$ extra parameters and $0.2\%$ FLOPs). Inside each shared attention block right before $W_O$, DeltaLoop normalizes the attention context to strip raw spikes, softly erases directional overlap with the previous pass via learned per-head projection, and modulates write strength with a bounded channel-wise gate conditioned on per-head norms. Because this control acts solely on the write path, it works directly with both full and block-level depth routing (\textbf{Block-DeltaLoop}) and already improves standard additive loops on its own.

Across IsoFLOPs pre-training up to $1{\times}10^{20}$ FLOPs, DeltaLoop removes the upward scaling wall of unconstrained routing, matches a standard looped model trained with $1.51\times$ the compute, and improves $22$-task DCLM \textsc{CORE} accuracy. On controlled cross-layer comparisons, it outperforms $4$-stream mHC with a single residual stream and $8.1\times$ fewer added parameters, widens its lead over Full AttnRes by $2.65\times$ at deeper recurrence ($R{=}8$), and stabilizes $N{=}8$ block-level routing to outperform Full AttnRes at $1.46\times$ faster training ($1.53\times$ at inference) with $54.3\%$ less inference memory.

\section{Related Work}
\label{sec:related}

\subsection{Looped Transformers}

Looped Transformers refine token representations by repeatedly applying a shared stack of layers \citep{dehghani2019universal,lan2020albert}. This recurrence allows a fixed set of parameters to implement iterative algorithms \citep{giannou2023looped,yang2024looped}, and recent work extends it to language model pre-training and latent reasoning \citep{saunshi2025reasoning,geiping2025scaling,zhu2025scaling}. Related variants relax strict weight tying with layer-wise LoRA adapters \citep{bae2025relaxed} or adaptive token-level recursion \citep{bae2025mor}.

These models also differ in how later passes access earlier representations. Standard additive loops accumulate updates in a running sum. Concurrent work instead adds depth-wise attention on the \emph{read} side, using learned temporal decay \citep{li2026loopattnres} or attending to earlier residual blocks over the full history or a sliding window as in ARLoop \citep{yao2026arloop}.

\begin{figure*}[t]
\centering
\includegraphics[width=\textwidth]{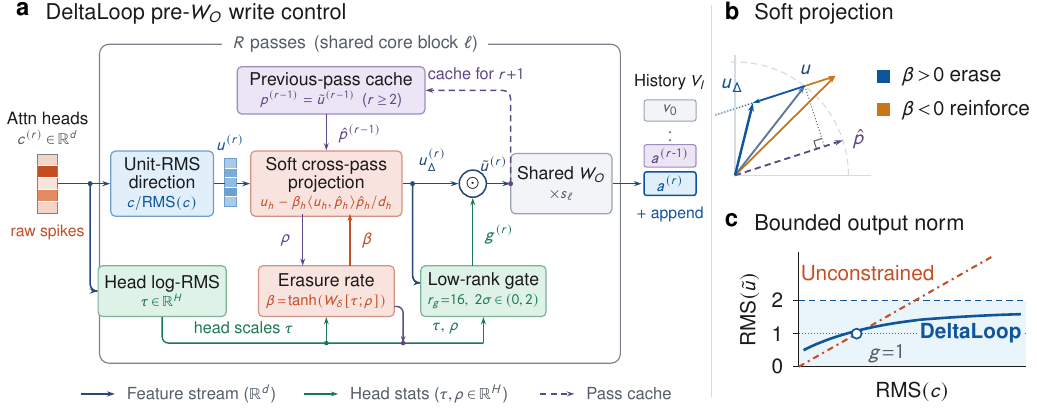}
\vskip -0.05in
\caption{\textbf{a,}~Overview of DeltaLoop's write controller. \textbf{b,}~Cross-pass directional control. \textbf{c,}~Bounded write magnitude.}
\label{fig:method}
\vskip -0.08in
\end{figure*}

\subsection{Cross-Layer Residual Routing and Stability}

In Pre-Norm Transformers \citep{he2016identity,vaswani2017attention}, the residual stream can grow in magnitude with depth, reducing the relative contribution of later sublayers \citep{xiong2020layernorm,sun2025curse,kim2025periln}. To stabilize training, ReZero multiplies each residual branch by a learnable scalar initialized to zero \citep{bachlechner2021rezero}, and DeepNorm combines skip-connection scaling with depth-dependent initialization \citep{wang2024deepnet}.

Other approaches change how layers combine earlier representations. DenseFormer \citep{pagliardini2024denseformer}, LAuReL \citep{menghani2025laurel}, and value-residual designs \citep{zhou2025valueres} aggregate earlier states with learned cross-layer weights. Hyper-Connections learn to mix parallel residual streams \citep{zhu2025hyperconnections}, and mHC constrains the mixing matrix to be doubly stochastic \citep{xie2025mhc}. With Attention Residuals (AttnRes), each layer uses a learned query to assign token-specific weights to earlier outputs \citep{chen2026attnres}.

Under weight sharing, the same attention layer can contribute similar updates on successive passes. DeltaLoop keeps read-side routing unchanged (e.g., AttnRes) and controls the direction and magnitude of each shared attention \emph{write}.

\section{DeltaLoop}
\label{sec:method}

\subsection{Diagnosing the Residual Write Bottleneck}
\label{sec:write_bottleneck}

A looped Transformer reuses $L_{\mathrm{core}}$ shared core blocks across $R$ passes. Attention Residuals (AttnRes) \citep{chen2026attnres} replace additive residual accumulation by storing prior sublayer outputs $V_l = [v_0, \dots, v_{l-1}]$ and forming the input $h_l \in \mathbb{R}^d$ to sublayer $l$ via softmax attention with a learned query $w_l \in \mathbb{R}^d$:
\begin{align}
  h_l &= \sum_{i=0}^{l-1} \alpha_{l \to i}\, v_i,
  \label{eq:attnres_read} \\
  \alpha_{l \to i} &= \frac{\exp\!\big(w_l^\top \mathrm{RMSNorm}(v_i)\big)}{\sum_{j=0}^{l-1} \exp\!\big(w_l^\top \mathrm{RMSNorm}(v_j)\big)},
  \nonumber
\end{align}
where $\mathrm{RMSNorm}(x) = x / \mathrm{RMS}(x)$ with $\mathrm{RMS}(x) = \|x\|_2 / \sqrt{d}$. Block AttnRes reduces memory by summing consecutive sublayers into $N$ coarse blocks before applying \cref{eq:attnres_read}.

\begin{table}[t]
\caption{Core Attention ($W_O$) and FFN ($W_2$) write diagnostics ($3{\times}10^{19}$ FLOPs; FineWeb-Edu validation). \textit{Doc Cos}: cross-document cosine (passes $3$--$4$); \textit{Eff.\ Rank}: Participation Ratio.}
\label{tab:write_diag}
\vskip 0.04in
\begin{center}
\begin{footnotesize}
\setlength{\tabcolsep}{3.6pt}
\resizebox{\columnwidth}{!}{%
\begin{tabular}{llccc}
\toprule
Size & Method & Doc Cos ($\downarrow$) & RMS ($\downarrow$) & Eff.\ Rank ($\uparrow$) \\
\midrule
\multicolumn{5}{l}{\emph{Shared Attention ($W_O$)}} \\
636M & Std.\ Loop & $-0.021$ & $0.43$ & $34.6\%$ \\
     & Full AttnRes & \textcolor[HTML]{B83A14}{\textbf{0.421}} & \textcolor[HTML]{B83A14}{\textbf{2.26}} {\scriptsize ($5.3\times$)} & \textcolor[HTML]{B83A14}{\textbf{13.7\%}} \\
\addlinespace[1.5pt]
1.1B & Std.\ Loop & $-0.009$ & $0.62$ & $31.4\%$ \\
     & Full AttnRes & \textcolor[HTML]{B83A14}{\textbf{0.553}} & \textcolor[HTML]{B83A14}{\textbf{7.85}} {\scriptsize ($12.6\times$)} & \textcolor[HTML]{B83A14}{\textbf{9.7\%}} \\
\midrule
\multicolumn{5}{l}{\emph{Shared FFN ($W_2$), same blocks}} \\
636M & Std.\ Loop & $0.067$ & $0.54$ & $52.9\%$ \\
     & Full AttnRes & $0.141$ & $1.11$ {\scriptsize ($2.1\times$)} & $57.2\%$ \\
\addlinespace[1.5pt]
1.1B & Std.\ Loop & $0.078$ & $0.77$ & $49.5\%$ \\
     & Full AttnRes & $0.253$ & $2.65$ {\scriptsize ($3.4\times$)} & $46.7\%$ \\
\bottomrule
\end{tabular}}
\end{footnotesize}
\end{center}
\vskip -0.10in
\end{table}

Although \cref{eq:attnres_read} selects history by content, it normalizes keys while summing raw values $v_i$, so each write's effective share of $h_l$ scales with $\alpha_{l \to i}\|v_i\|_2$. Since $h_l$ enters Pre-RMSNorm directly, $(\nabla_{h_l}\mathcal{L})^\top h_l = 0$, so the routing logit $s_{l,i} = w_l^\top \mathrm{RMSNorm}(v_i)$ has exact gradient
\[
  \frac{\partial \mathcal{L}}{\partial s_{l,i}}
  = \alpha_{l \to i}\,\|v_i\|_2\,\big((\nabla_{h_l}\mathcal{L})^\top \hat{v}_i\big),
  \qquad \hat{v}_i = \frac{v_i}{\|v_i\|_2}.
\]
Larger writes can therefore amplify router gradients, while key normalization alone leaves $\|v_i\|_2$ unconstrained. Physical layers with distinct parameters emit nearly orthogonal pre-$W_O$ contexts ($\cos \approx 0.00$, \cref{tab:internal_chain}), so without looping norm drift stays confined to one depth. Under weight sharing, however, the same block runs all $R$ passes with aligned adjacent-pass contexts ($\cos \approx 0.63$--$0.70$), so once a block grows large, all $R$ passes emit aligned spikes. Under Block AttnRes, summing consecutive sublayers inside each block lets these spikes dominate before routing.

Empirical diagnostics confirm this breakdown. In \cref{tab:write_diag}, Standard Loop keeps small write norms, near-zero cross-document cosine, and healthy $W_O$ rank. Full AttnRes instead inflates shared attention RMS by $5.3\times$--$12.6\times$, aligns unrelated documents, and cuts $W_O$ rank by over half, with the same pattern at compute-optimal checkpoints (\cref{tab:ana_norm_rank}). Co-located FFNs keep moderate norms and healthy $W_2$ rank (\cref{sec:ana_norm}). Stabilizing looped routing thus calls for controlling both write amplitude and cross-pass overlap right before shared $W_O$.

\subsection{Decoupled Write Control}
\label{sec:deltaloop}

To resolve both failure modes from \cref{sec:write_bottleneck}, DeltaLoop inserts a lightweight controller before $W_O$ inside every shared core block (\cref{fig:method}). On pass $r \in \{1, \dots, R\}$ of core block $\ell \in \{1, \dots, L_{\mathrm{core}}\}$, let $c^{(r)} \in \mathbb{R}^d$ denote the multi-head attention context with $H$ heads of width $d_h = d/H$, and let $p^{(r-1)} \in \mathbb{R}^d$ be the block's cached pre-$W_O$ state from pass $r{-}1$. Rather than writing $a^{(r)} = W_O c^{(r)}$ directly into $V_l$, the controller decouples \emph{what direction} a pass writes from \emph{how strongly} it writes through directional de-duplication and bounded gating, steered by compact head-level statistics.

\paragraph{Directional control.}
To remove raw spikes while preventing pass $r$ from repeating pass $r{-}1$, we write $x_h \in \mathbb{R}^{d_h}$ for the $h$-th head slice of any $x \in \mathbb{R}^d$ ($h = 1, \dots, H$), normalize $c^{(r)}$ globally across all $d$ channels to a unit-RMS direction $u^{(r)} \in \mathbb{R}^d$, and for $r \ge 2$ subtract a learned erasure fraction $\beta^{(r)}_h \in (-1, 1)$ along the unit-RMS cached head direction $\hat{p}^{(r-1)}_h = p^{(r-1)}_h / \mathrm{RMS}(p^{(r-1)}_h)$:
\begin{align}
  u^{(r)} &= \frac{c^{(r)}}{\mathrm{RMS}(c^{(r)})},
  \label{eq:soft_gs} \\
  u_{\Delta, h}^{(r)} &= u^{(r)}_h - \beta^{(r)}_h \frac{\big\langle u^{(r)}_h,\, \hat{p}^{(r-1)}_h \big\rangle}{d_h}\,\hat{p}^{(r-1)}_h \quad (r \ge 2),
  \nonumber
\end{align}
yielding $u_\Delta^{(r)} \in \mathbb{R}^d$, with $u_\Delta^{(1)} = u^{(1)}$ on the first pass. Global normalization strips spikes while keeping relative head energy intact. In \cref{eq:soft_gs}, each head leaves components orthogonal to $\hat{p}^{(r-1)}_h$ unchanged and scales the repeated component by $1 - \beta^{(r)}_h$. Allowing $\beta^{(r)}_h \in (-1, 1)$ instead of hard orthogonalization at $\beta_h \equiv 1$ lets heads erase drift when positive, pass features through near zero, or reinforce cues when negative. Each block caches only its own prior pass since distinct physical blocks are already nearly orthogonal before $W_O$ (\cref{tab:internal_chain}).

\paragraph{Magnitude control.}
Normalization alone forces every token to write with equal norm, so we restore selective write strength via a bounded channel-wise gate $g^{(r)} \in (0, 2)^d$ and a learnable per-block scalar $s_\ell \in \mathbb{R}$:
\begin{equation}
  \tilde{u}^{(r)} = g^{(r)} \odot u_\Delta^{(r)}, \qquad
  a^{(r)} = W_O\big(s_\ell\,\tilde{u}^{(r)}\big),
  \label{eq:write_out}
\end{equation}
where $\odot$ denotes the element-wise product. Here $\tilde{u}^{(r)} \in \mathbb{R}^d$ is the controlled pre-$W_O$ vector: it overwrites $p^{(r)} \leftarrow \tilde{u}^{(r)}$ for pass $r{+}1$, while $a^{(r)}$ enters $V_l$. Centered at $1$, the $(0, 2)$ gate attenuates noisy channels toward $0$ or boosts salient ones up to $2\times$, while the static scalar $s_\ell$ sets block $\ell$'s scale across all tokens and passes. Because $u^{(r)}$ has unit RMS, the soft projection scales norm by at most $2\times$ over $(-1, 1)$ and is non-expansive for $\beta_h \ge 0$, and $g^{(r)} \in (0, 2)^d$; hence the pre-$W_O$ norm is strictly bounded, with $\mathrm{RMS}(\tilde{u}^{(r)}) < 2$ for $\beta^{(r)}_h \ge 0$ and $< 4$ in general, independent of $c^{(r)}$ (\cref{fig:method}c).

\paragraph{Controller parameterization.}
To inform $\beta^{(r)}$ and $g^{(r)}$ how strongly each head fired and how much it repeats pass $r{-}1$ without leaking raw norms into $V_l$, we summarize these cues in head vectors $\tau^{(r)}, \rho^{(r)} \in \mathbb{R}^H$ with log-RMS $\tau^{(r)}_h = \log(\mathrm{RMS}(c^{(r)}_h) + \varepsilon)$ and cosine similarity $\rho^{(r)}_h = \cos(u^{(r)}_h, p^{(r-1)}_h)$, setting $\rho^{(1)} = \mathbf{0}$ on pass $1$, and predict $\beta^{(r)} \in (-1, 1)^H$ and $g^{(r)} \in (0, 2)^d$ as
\begin{align}
  \beta^{(r)} &= \tanh\!\Big(W_\delta \big[\tau^{(r)};\, \rho^{(r)}\big]\Big),
  \label{eq:param_beta} \\
  g^{(r)} &= 2\,\sigma\!\Big(W_{\mathrm{up}}\,\mathrm{SiLU}\!\big(W_{\mathrm{down}}\big[u_\Delta^{(r)};\, \tau^{(r)};\, \rho^{(r)}\big]\big)\Big),
  \label{eq:param_gate}
\end{align}
where $[\cdot\,;\,\cdot]$ denotes concatenation, $\sigma(\cdot)$ is the logistic sigmoid, $W_\delta \in \mathbb{R}^{H \times 2H}$ maps head statistics to erasure rates, and $W_{\mathrm{down}} \in \mathbb{R}^{r_g \times (d+2H)}$, $W_{\mathrm{up}} \in \mathbb{R}^{d \times r_g}$ form a rank-$r_g$ bottleneck with $r_g = 16$, avoiding an $\mathcal{O}(d^2)$ projection. Raw magnitudes in $c^{(r)}$ enter only through bounded $\tanh$ and $2\sigma$, guiding control without leaking spikes into $a^{(r)}$.

Together, \cref{eq:soft_gs,eq:write_out,eq:param_beta,eq:param_gate} resolve both halves of \cref{sec:write_bottleneck}: bounded gating eliminates norm spikes that dominate \cref{eq:attnres_read} and block sums, while soft erasure curbs static drift and preserves shared $W_O$ rank.

\begin{figure*}[t]
\centering
\includegraphics[width=\textwidth]{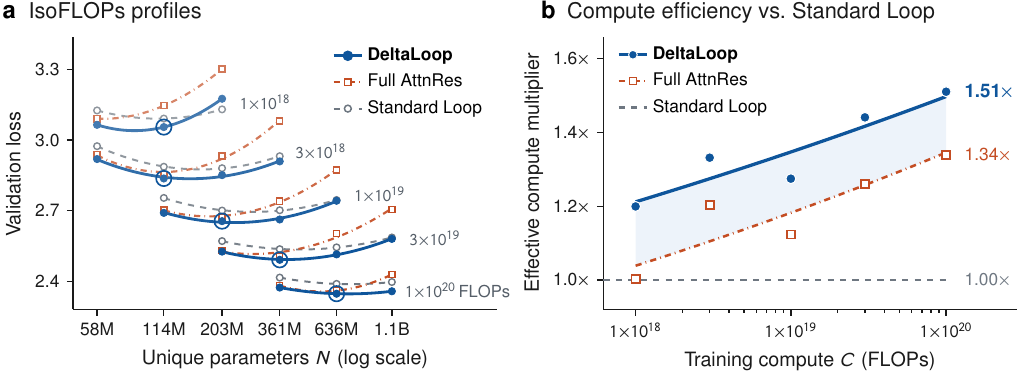}
\vskip -0.06in
\caption{\textbf{a,}~IsoFLOPs profiles with quadratic fits. Blue rings mark DeltaLoop's lowest observed loss at each budget. \textbf{b,}~Compute multipliers relative to Standard Loop, estimated from observed minima (points) and fitted losses (curves).}
\label{fig:scaling}
\vskip -0.04in
\end{figure*}

\paragraph{Initialization and overhead.}
We initialize $W_\delta = \mathbf{0}$, $W_{\mathrm{up}} = \mathbf{0}$, draw $W_{\mathrm{down}}$ randomly, and calibrate $s_\ell$ at step $0$ to the baseline pre-$W_O$ context RMS. Thus $\beta^{(r)} = \mathbf{0}$ and $g^{(r)} = \mathbf{1}$ initially, starting from plain unit-RMS normalization at matched scale; random $W_{\mathrm{down}}$ supplies non-zero features to $W_{\mathrm{up}}$ from step $1$, while $W_\delta$ gets gradients directly via $[\tau^{(r)};\, \rho^{(r)}]$. Because write control stays internal to each shared attention block and leaves read routing unchanged, it applies directly to full depth routing (\textbf{DeltaLoop}), $N$-block routing (\textbf{Block-DeltaLoop}), and additive loops. With $r_g = 16$, it adds only $0.05\%$--$0.12\%$ parameters and roughly $0.2\%$ training FLOPs (Appendix~\ref{app:setup}), storing just one overwritten cache tensor $p^{(r-1)}$ per block without expanding the residual history $V_l$ (\cref{sec:exp_eff}).

\section{Experiments}
\label{sec:experiments}

\subsection{Experimental Setup}
\label{sec:exp_setup}

\paragraph{Backbone and model sizes.}
All models are decoder-only looped Transformers with a Prelude--Core--Coda layout ($L_{\mathrm{pre}} + L_{\mathrm{core}} \times R + L_{\mathrm{coda}}$) and default recurrence $R{=}4$ unless noted otherwise. We sweep six physical sizes ($58\text{M}$, $114\text{M}$, $203\text{M}$, $361\text{M}$, $636\text{M}$, and $1.1\text{B}$ unique parameters; $20$--$40$ executed layers; $91.1\text{M}$--$2.58\text{B}$ effective parameters). Full model specifications appear in \cref{tab:model_specs}.

\paragraph{Training and evaluation protocol.}
Following Chinchilla \citep{hoffmann2022chinchilla}, we evaluate five compute budgets from $1{\times}10^{18}$ to $1{\times}10^{20}$ FLOPs across $3$--$4$ model sizes per budget. Models are trained from scratch on FineWeb-Edu \citep{penedo2024fineweb} at sequence length $512$ with matched data order and cosine learning-rate schedules per tier. We report held-out validation cross-entropy loss (${\sim}100\text{M}$ tokens) and evaluate compute-optimal checkpoints at $1{\times}10^{19}$ FLOPs and above on the $22$-task DCLM \textsc{CORE} suite \citep{li2024dclm}. Full hyperparameters and per-run results appear in Appendix~\ref{app:setup}.

\begin{table*}[t]
\caption{Compute-optimal validation loss, compute efficiency, and downstream performance across three training budgets.}
\label{tab:isoflops_envelope}
\vskip 0.06in
\begin{center}
\begin{footnotesize}
\setlength{\tabcolsep}{6.0pt}
\begin{tabular}{lccccccccc}
\toprule
& & \multicolumn{3}{c}{Compute-Optimal Val.\ Loss ($\downarrow$)} & \multicolumn{2}{c}{Compute Mult.\ ($\uparrow$)} & \multicolumn{3}{c}{DCLM \textsc{CORE} ($\uparrow$)} \\
\cmidrule(lr){3-5} \cmidrule(lr){6-7} \cmidrule(lr){8-10}
FLOPs & Opt. & Loop & Full & \textbf{DeltaLoop} & Full & \textbf{DeltaLoop} & Loop & Full & \textbf{DeltaLoop} \\
\midrule
$1{\times}10^{19}$ & $203\text{M}$ & $2.7004$ & $2.6739$ & $\mathbf{2.6554}$ & $1.12\times$ & $\mathbf{1.27\times}$ & $8.61$  & $10.15$ & $\mathbf{11.30}$ \\
$3{\times}10^{19}$ & $361\text{M}$ & $2.5363$ & $2.5079$ & $\mathbf{2.4910}$ & $1.26\times$ & $\mathbf{1.44\times}$ & $11.43$ & $13.48$ & $\mathbf{14.63}$ \\
$1{\times}10^{20}$ & $636\text{M}$ & $2.3887$ & $2.3598$ & $\mathbf{2.3469}$ & $1.34\times$ & $\mathbf{1.51\times}$ & $17.06$ & $16.86$ & $\mathbf{18.24}$ \\
\bottomrule
\end{tabular}
\end{footnotesize}
\end{center}
\vskip -0.06in
\end{table*}

\subsection{IsoFLOPs Scaling Laws}
\label{sec:exp_scaling}

\paragraph{DeltaLoop achieves the best scaling frontier and reaches $1.51\times$ compute efficiency.}
Across our IsoFLOPs sweep (\cref{fig:scaling}, \cref{tab:isoflops_envelope,tab:full_isoflops}), we fit the compute-optimal frontier with a shared-$E$ power law ${L_m(C) = E + A_m (C/(1{\times}10^{19}))^{-\alpha_m}}$ ($R^2 \ge 0.999$):
\begin{align}
  L_{\mathrm{Loop}}(C)  &= 1.504 + 1.187\,(C/(1{\times}10^{19}))^{-0.126}, \nonumber \\
  L_{\mathrm{Full}}(C)  &= 1.504 + 1.162\,(C/(1{\times}10^{19}))^{-0.133}, \label{eq:scaling_fit} \\
  L_{\mathrm{Delta}}(C) &= 1.504 + 1.143\,(C/(1{\times}10^{19}))^{-0.132}. \nonumber
\end{align}
The compute multiplier is $C_{\mathrm{Loop}}(L)/C$, where $C_{\mathrm{Loop}}(L)$ is the compute required by Standard Loop to reach loss $L$, as estimated from \cref{eq:scaling_fit}. Both DeltaLoop and Full AttnRes steepen the scaling slope over Standard Loop ($\alpha \approx 0.132$ vs.\ $0.126$), while DeltaLoop attains the lowest prefactor and lowest validation loss at every compute budget (\cref{fig:overview}b). Across all five tiers, it lowers validation loss by $0.036$--$0.045$ over Standard Loop and by $0.013$--$0.035$ over Full AttnRes. This margin yields a steadily widening effective compute advantage that reaches $1.51\times$ over Standard Loop at $1{\times}10^{20}$ FLOPs, compared with $1.34\times$ for Full AttnRes (\cref{fig:scaling}b). Pure power laws and quadratic-minimum fits preserve the same ordering (\cref{tab:scaling_fits}).

\paragraph{Write control removes the upward scaling wall on larger models.}
Above the compute-optimal size at any fixed FLOPs budget, Full AttnRes bends sharply upward and falls behind Standard Loop by $0.032$--$0.171$ in validation loss on the largest model of every tier (\cref{fig:scaling}a, \cref{tab:full_isoflops}). As quadratic fits confirm (\cref{tab:scaling_fits}), this steep curvature shifts Full AttnRes's optimal size $N_{\mathrm{opt}}$ downward ($546\text{M}$ vs.\ $736\text{M}$ at $1{\times}10^{20}$ FLOPs) not through higher parameter efficiency, but by truncating gains on larger models. DeltaLoop eliminates this upward wall, lowers validation loss by $0.071$--$0.171$ relative to Full AttnRes on the largest models, and restores a flat IsoFLOPs basin ($N_{\mathrm{opt}}{=}713\text{M}$ at $1{\times}10^{20}$ FLOPs) that beats Standard Loop across every optimal and larger model from $3{\times}10^{18}$ to $1{\times}10^{20}$ FLOPs.

\paragraph{Scaling gains transfer consistently to $22$-task downstream performance.}
From $1{\times}10^{19}$ to $1{\times}10^{20}$ FLOPs (\cref{tab:isoflops_envelope}; per-task breakdown in \cref{tab:core_breakdown}), DeltaLoop leads on $22$-task DCLM \textsc{CORE} and reaches $18.24\%$ at $1{\times}10^{20}$ FLOPs ($+1.18$ percentage points over Standard Loop and $+1.38$ over Full AttnRes). At $1{\times}10^{20}$ FLOPs, Full AttnRes falls slightly below Standard Loop ($16.86\%$ vs.\ $17.06\%$) despite lower validation loss, whereas DeltaLoop widens its downstream lead as compute scales.

\subsection{Comparison with Cross-Layer Routing Baselines}
\label{sec:exp_external}

\begin{table}[t!]
\caption{Cross-layer routing baselines on the $361\text{M}$ model. Validation loss ($\downarrow$) at $1{\times}10^{19}$ and $3{\times}10^{19}$ FLOPs.}
\label{tab:external_baselines}
\vskip 0.06in
\begin{center}
\begin{footnotesize}
\setlength{\tabcolsep}{4.5pt}
\begin{tabular}{lcccc}
\toprule
Method & +Params & Strm. & $1{\times}10^{19}$ & $3{\times}10^{19}$ \\
\midrule
Standard Loop & $0$ & $1\times$ & $2.7018$ & $2.5363$ \\
HC ($n{=}4$) & $+0.19\text{M}$ & $4\times$ & $2.7151$ & $2.5220$ \\
mHC ($n{=}4$) & $+2.95\text{M}$ & $4\times$ & $2.6721$ & $2.4991$ \\
Full AttnRes & $+0.11\text{M}$ & $1\times$ & $2.7400$ & $2.5079$ \\
ARLoop-SW & $+0.11\text{M}$ & $1\times$ & $2.7804$ & $2.5429$ \\
\midrule
\textbf{DeltaLoop} & $+0.36\text{M}$ & $1\times$ & $\mathbf{2.6625}$ & $\mathbf{2.4910}$ \\
\bottomrule
\end{tabular}
\end{footnotesize}
\end{center}
\vskip -0.08in
\end{table}

We compare DeltaLoop against four cross-layer routing baselines on the same $361\text{M}$ looped backbone at $1{\times}10^{19}$ FLOPs (where $361\text{M}$ exceeds the compute-optimal size) and at the compute-optimal $3{\times}10^{19}$ FLOPs. The baselines cover multi-stream residual mixing via Hyper-Connections (HC, $n{=}4$) \citep{zhu2025hyperconnections} and Manifold-Constrained Hyper-Connections (mHC, $n{=}4$, $20$-step Sinkhorn) \citep{sinkhorn1967concerning,xie2025mhc}, and single-stream depth attention via Full AttnRes \citep{chen2026attnres} and sliding-window ARLoop-SW ($W{=}3$) \citep{yao2026arloop}.

\paragraph{DeltaLoop outperforms all routing baselines with a single residual stream.}
Across both compute budgets in \cref{tab:external_baselines}, DeltaLoop achieves the lowest validation loss ($2.6625$ at $1{\times}10^{19}$ FLOPs and $2.4910$ at $3{\times}10^{19}$ FLOPs, $0.039$ and $0.045$ below Standard Loop). Among prior methods, manifold-constrained mHC is the strongest baseline ($2.6721$ and $2.4991$), yet DeltaLoop beats $4$-stream mHC in both regimes at $1\times$ stream width (vs.\ $4\times$) and with $8.1\times$ fewer added parameters ($+0.36\text{M}$ vs.\ $+2.95\text{M}$). Across routing families, constraining updates has a parallel effect. Just as Sinkhorn projection stabilizes mHC over unconstrained HC, write-side control allows DeltaLoop to beat both multi-stream mixing and read-only depth attention (Full AttnRes and ARLoop-SW) without expanding the residual stream.

\subsection{Block-Level Residual Routing}
\label{sec:exp_block}

\begin{figure}[t!]
\centering
\includegraphics[width=\columnwidth]{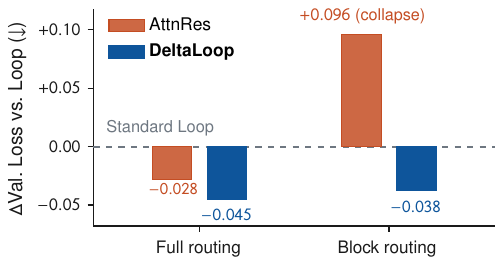}
\vskip -0.06in
\caption{Block-level routing ($N{=}8$) on $361\text{M}$ at $3{\times}10^{19}$ FLOPs ($\Delta\text{Val.\ Loss}$ vs.\ Standard Loop; \cref{tab:app_stress}).}
\label{fig:block}
\vskip -0.08in
\end{figure}

Storing every sublayer output makes full-history depth routing expensive as executed depth grows. In non-recurrent Transformers, Block AttnRes \citep{chen2026attnres} avoids this overhead by summing consecutive sublayers into $N{=}8$ blocks, recovering most of Full AttnRes's gains in practice. In looped models, however, summing consecutive shared-weight sublayers before block-boundary RMSNorm leaves less room to tolerate unconstrained writes, as anticipated in \cref{sec:write_bottleneck}.

\paragraph{Bounding writes stabilizes block-level routing and beats full-history baselines.}
\Cref{fig:block} compares both methods on $361\text{M}$ at $3{\times}10^{19}$ FLOPs (\cref{tab:app_stress}), where Full AttnRes still outperforms Standard Loop ($-0.028$). Even in this setting, Block AttnRes breaks down early in training and finishes $+0.096$ worse than Standard Loop. Applying DeltaLoop to the same blocks (\textbf{Block-DeltaLoop}) removes the instability, lowers validation loss by $0.038$ below Standard Loop, preserves most of Full-DeltaLoop's $-0.045$ gain, and outperforms Full AttnRes ($-0.028$). Write-side control thus transfers cleanly across routing granularities and makes block-level routing practical in looped Transformers, whose speed and memory advantages we measure in \cref{sec:exp_eff}.

\subsection{Performance Across Recurrence Depths}
\label{sec:exp_depth}

\begin{figure}[t!]
\centering
\includegraphics[width=\columnwidth]{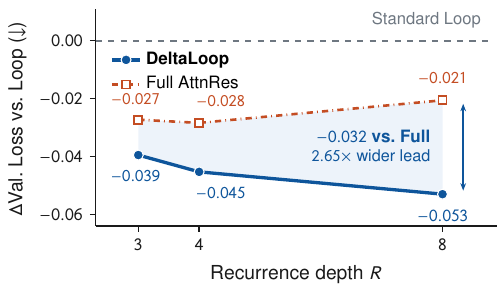}
\vskip -0.06in
\caption{Recurrence-depth scaling ($R \in \{3, 4, 8\}$) on $361\text{M}$ at $3{\times}10^{19}$ FLOPs ($\Delta\text{Val.\ Loss}$ vs.\ Standard Loop; \cref{tab:app_stress}).}
\label{fig:depth}
\vskip -0.08in
\end{figure}

Scaling computation by looping the same layers more times is a central motivation of looped Transformers. Yet increasing recurrence depth also forces each shared attention block to write into the residual stream more often, making deeper loops a direct test of whether residual routing holds up under heavier parameter reuse.

\paragraph{DeltaLoop's advantage widens with recurrence depth.}
Sweeping $R \in \{3, 4, 8\}$ on $361\text{M}$ at $3{\times}10^{19}$ FLOPs (\cref{fig:depth}, \cref{tab:app_stress}) reveals opposite trends. Full AttnRes shows diminishing returns once loops deepen, with its margin over Standard Loop peaking early and narrowing at $R{=}8$. DeltaLoop moves in the opposite direction, growing its gain over Standard Loop steadily to $-0.053$ at $R{=}8$ and widening its lead over Full AttnRes to $-0.032$. Without write control, read-side routing struggles to keep benefiting from extra passes, whereas bounding shared writes lets deeper recurrence remain effective. Together with the size-scaling results in \cref{sec:exp_scaling}, this shows that write control resolves the same bottleneck whether a looped model scales in width or in recurrence depth.

\subsection{Component Ablation}
\label{sec:exp_ablation}

\begin{table}[t!]
\caption{Component ablation on $361\text{M}$ ($1{\times}10^{19}$ FLOPs).}
\label{tab:component_ablation}
\vskip 0.04in
\begin{center}
\begin{footnotesize}
\renewcommand{\arraystretch}{0.94}
\setlength{\tabcolsep}{4.5pt}
\begin{tabular}{lcc}
\toprule
Variant & +Params & Val.\ Loss ($\downarrow$) \\
\midrule
Standard Loop & $0$ & $2.7018$ \\
Full AttnRes (read routing only) & $+110.1\text{K}$ & $2.7400$ \\
\midrule
\textbf{DeltaLoop (Full)} & $+364.5\text{K}$ & $\mathbf{2.6625}$ \\
\quad w/o amplitude control ($\beta$ only) & $+114.9\text{K}$ & $2.7471$ \\
\quad w/o soft erasure ($\beta{\equiv}0$) & $+357.8\text{K}$ & $2.6865$ \\
\quad w/ hard orthogonal ($\beta{\equiv}1$) & $+359.7\text{K}$ & $2.6975$ \\
\quad w/o read routing (Loop + write) & $+254.4\text{K}$ & $2.6793$ \\
\bottomrule
\end{tabular}
\end{footnotesize}
\end{center}
\vskip -0.10in
\end{table}

\paragraph{Separating write stability, soft orthogonalization, and read routing.}
\Cref{tab:component_ablation} examines each component of DeltaLoop on the $361\text{M}$ model at $1{\times}10^{19}$ FLOPs. Leaving write amplitudes unbounded still allows Full AttnRes to collapse even when soft projection is enabled. Bounding write amplitudes stabilizes training and moves the model ahead of Standard Loop, but much of the full gain is still missing until learned soft orthogonalization is added across passes. Enforcing hard orthogonal projection instead removes most of that gain. Shared passes do not simply want mutually orthogonal updates; some layers need to carry information forward across passes while others erase redundant drift, a division we observe directly in \cref{sec:ana_dir}. Write control also helps without a depth router. Applied directly to a standard additive loop, it already improves cleanly over Standard Loop, and combining it with read-side routing lowers validation loss further.

\subsection{Runtime and Memory Efficiency}
\label{sec:exp_eff}

\begin{figure}[t!]
\centering
\includegraphics[width=\columnwidth]{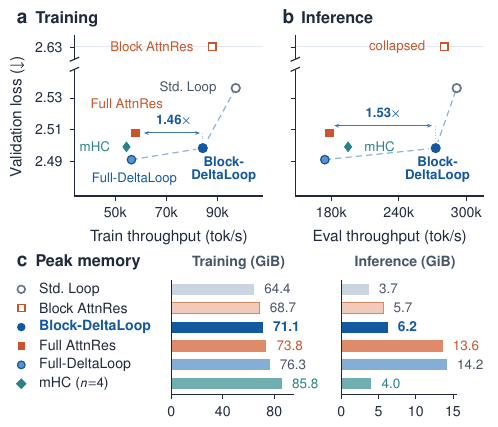}
\vskip -0.06in
\caption{Validation loss ($3{\times}10^{19}$ FLOPs) vs.\ throughput (\textbf{a}--\textbf{b}) and peak memory (\textbf{c}) on $361\text{M}$ ($L{=}512$, $B{=}64$; Appendix~\ref{app:efficiency}).}
\label{fig:efficiency}
\vskip -0.08in
\end{figure}

\begin{figure*}[t]
\centering
\includegraphics[width=\textwidth]{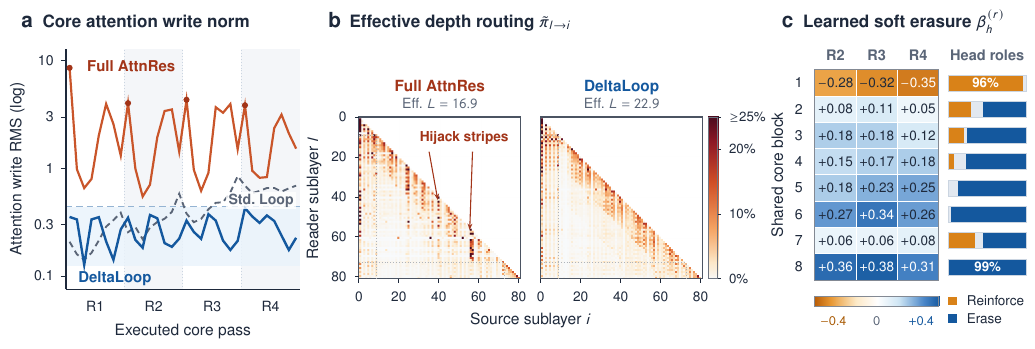}
\vskip -0.08in
\caption{Mechanistic probes on $636\text{M}$ ($3{\times}10^{19}$ FLOPs): core write RMS (\textbf{a}), effective routing share $\tilde{\pi}_{l\to i} \propto \alpha_{l\to i}\|v_i\|_2$ (\textbf{b}), and learned erasure $\beta_h^{(r)}$ (\textbf{c}).}
\label{fig:mechanism}
\vskip -0.09in
\end{figure*}

\paragraph{Write control adds minimal runtime and memory overhead.}
\Cref{fig:efficiency} compares validation loss, throughput, and peak memory on the $361\text{M}$ model, with full benchmarks in Appendix~\ref{app:efficiency}. At the same routing granularity, DeltaLoop adds very little cost over AttnRes. Relative to Full AttnRes, Full-DeltaLoop increases step time by $2.7\%$ in training and $2.3\%$ at inference with minimal memory overhead, yet reaches the lowest validation loss overall. Relative to Block AttnRes, Block-DeltaLoop adds $4.4\%$ in training and $2.8\%$ at inference while stabilizing block-level routing. Because the write rule itself is lightweight, Block-DeltaLoop stays close to an unrouted Standard Loop, keeping $87\%$ of its training throughput and $94\%$ of its inference throughput. Compared with Full AttnRes, it achieves lower validation loss at $1.46\times$ the training speed and $1.53\times$ the inference speed while cutting inference memory by $54.3\%$.

\section{Analysis}
\label{sec:analysis}

\subsection{Write Amplitudes and \texorpdfstring{$W_O$}{WO} Rank}
\label{sec:ana_norm}

\paragraph{DeltaLoop removes periodic write spikes and recovers $W_O$ rank.}
In \cref{fig:mechanism}a ($636\text{M}$), Full AttnRes produces sharp write spikes that repeat at the same shared core blocks across passes $R_1$--$R_4$, matching the weight-sharing amplification described in \cref{sec:write_bottleneck}. Across all four checkpoints in \cref{tab:ana_norm_rank} ($361\text{M}$ and $636\text{M}$), Full AttnRes pushes peak write RMS up to $8.69$ and depresses shared $W_O$ effective rank. DeltaLoop confines peak write RMS to a narrow $0.40$--$0.44$ band across every regime, up to $20\times$ lower than Full AttnRes and even below Standard Loop. It also cuts peak absolute activations by $6.6\times$--$19\times$ and raises shared $W_O$ effective rank by $3.0$--$7.3$ percentage points over Full AttnRes, while co-located FFN norms and $W_2$ rank remain healthy.

\paragraph{Why collapse hits shared attention while sparing non-looped layers and FFNs.}
Stage-wise probes in \cref{tab:attn_vs_ffn} ($361\text{M}$--$1.1\text{B}$, $3{\times}10^{19}$ FLOPs) show that this collapse is specific to shared core attention rather than a position-$0$ attention sink \citep{xiao2024streamingllm,sun2024massive}, since Full AttnRes assigns less weight to position~$0$ than Standard Loop at every scale. Within the same Full AttnRes models, non-looped final attention layers retain healthy $W_O$ rank, isolating parameter sharing as the trigger for shared $W_V$ and $W_O$ to collapse together. Co-located SwiGLU FFNs also stay healthy because their multiplicative gate expands activation rank by $2.0\times$--$2.8\times$ before $W_2$, while FFN readers draw $4.1\times$--$5.0\times$ more weight from token embeddings $v_0$. Placing write control before $W_O$ supplies the missing buffer for shared attention, cutting final-pass cross-document cosine by $56\%$--$59\%$ at $636\text{M}$ and $1.1\text{B}$.

\subsection{Depth-Wise Routing Balance}
\label{sec:ana_routing}

\paragraph{Bounding write norms removes routing hijacking and restores balanced fusion.}
Because \cref{eq:attnres_read} sums unnormalized values, each source's norm-weighted effective share $\tilde{\pi}_{l\to i} \propto \alpha_{l\to i}\|v_i\|_2$ depends on both the softmax weight $\alpha_{l\to i}$ and the write norm $\|v_i\|_2$. When one write has a much larger $\|v_i\|_2$, it can dominate many later layers even under modest softmax weights. In \cref{fig:mechanism}b (left), Full AttnRes's repeating spikes (\cref{fig:mechanism}a) therefore appear as dark vertical hijack stripes: at $636\text{M}$, a single attention pass takes $17.3\%$ of the average effective share $\tilde{\pi}$, and $56.9\%$ of readers draw over $15\%$ of $\tilde{\pi}$ from one source. DeltaLoop cuts write-norm variation (CV) by $58\%$--$66\%$ across $361\text{M}$ and $636\text{M}$, removing those stripes in \cref{fig:mechanism}b (right) and restoring a clean diagonal with balanced cross-layer mixing. On $636\text{M}$, peak single-source share drops to $5.1\%$, readers above the $15\%$ threshold fall to $24.6\%$, and effective routing depth rises from $16.9$ to $22.9$ layers. Bounding writes also frees the router itself (\cref{tab:routing_full}): Full AttnRes must suppress raw core-attention weights $\alpha$ to $31.7\%$--$35.9\%$ to offset spikes, while DeltaLoop lets the router assign $64.6\%$--$67.6\%$ raw weight to core attention.

\subsection{Cross-Round Directions and Soft Erasure}
\label{sec:ana_dir}

\paragraph{Learned erasure rates split across depth from reinforcement to erasure.}
For each shared block on passes $r \ge 2$, the learned rate $\beta_h^{(r)}$ scales the component aligned with that block's own prior pass by $1 - \beta_h^{(r)}$, reinforcing repeated directions when negative and erasing them when positive. \Cref{fig:mechanism}c reveals a clear depth specialization at $636\text{M}$: block~$1$ learns reinforcement across $96\%$ of its heads (mean $-0.28$ to $-0.35$), while deeper core blocks turn strongly positive and reach $96\%$--$99\%$ erasing heads in blocks~$6$ and~$8$. Hard orthogonalization ($\beta_h \equiv 1$) forces every block and head to erase, stripping away this early-block reinforcement and explaining its regression in \cref{tab:component_ablation}. \Cref{fig:app_cross_scale} confirms that this early-to-deep split, together with the routing hijack removal from \cref{sec:ana_routing}, holds consistently at $361\text{M}$ and $1.1\text{B}$.

\paragraph{Soft erasure cuts cross-document collapse without breaking same-token continuity.}
This learned balance selectively removes shared-direction collapse across unrelated inputs. In \cref{tab:ana_cosine}, Full AttnRes pushes post-$W_O$ cross-document cosine \citep{ethayarajh2019contextual} to $0.221$ at $361\text{M}$ and $0.451$ at $636\text{M}$, and DeltaLoop reduces it by $47\%$--$64\%$ while keeping same-token adjacent-pass cosine at $0.60$--$0.63$. Probing before ($c$) and after ($\tilde{u}$) write control (\cref{tab:internal_chain}) shows that it removes $61\%$--$66\%$ of cross-document cosine while keeping adjacent-pass cosine at $0.51$--$0.58$.

\section{Conclusion}
\label{sec:conclusion}

We studied residual propagation in looped Transformers and found that weight sharing creates a write-side bottleneck in shared attention. When cross-layer routing controls how layers read earlier states without bounding what shared attention writes, repeated passes amplify norm spikes, collapse cross-document directions, and reduce $W_O$ rank. DeltaLoop regulates shared attention writes right before $W_O$ through context normalization, soft cross-pass erasure, and a bounded per-head-norm gate. Across IsoFLOPs pre-training up to $1{\times}10^{20}$ FLOPs, DeltaLoop lowers validation loss at every compute tier, matches a $1.51\times$-compute standard looped model, and raises $22$-task \textsc{CORE} accuracy. It outperforms prior cross-layer routing baselines, widens its margin over Full AttnRes at deeper recurrence, and stabilizes block-level routing to outperform Full AttnRes at much higher throughput. The same write control also improves standard additive loops without any read-side router.

Our study evaluates models up to $1.1\text{B}$ parameters; extending DeltaLoop to larger scales and MoE backbones is left to future work.

\newpage
\section*{Impact Statement}

This paper presents work whose goal is to advance the field of Machine Learning. There are many potential societal consequences of our work, none of which we feel must be specifically highlighted here.

\bibliography{references}
\bibliographystyle{icml2026}

\newpage
\appendix
\onecolumn

\section{Extended Experimental Details and Full IsoFLOPs Results}
\label{app:setup}

\paragraph{Architecture and training hyperparameters.}
All models use a Llama-style \citep{touvron2023llama} decoder-only Transformer \citep{vaswani2017attention} backbone with Pre-Norm RMSNorm \citep{zhang2019rmsnorm} ($\varepsilon{=}10^{-5}$; $\varepsilon{=}10^{-6}$ in routing and write-control normalizers), SwiGLU FFNs \citep{shazeer2020glu}, multi-head self-attention ($d_h{=}64$, $H_{\mathrm{kv}}{=}H$), RoPE \citep{su2024roformer} ($\theta{=}10{,}000$), and untied input/output embeddings, with depth-scaled truncated-normal initialization ($\sigma{=}0.02/\sqrt{2L_{\mathrm{phys}}}$, $L_{\mathrm{phys}}{=}L_{\mathrm{pre}}{+}L_{\mathrm{core}}{+}L_{\mathrm{coda}}$) on $W_O$, $W_2$, and $W_3$. We tokenize FineWeb-Edu \citep{penedo2024fineweb} with the TinyLlama tokenizer \citep{zhang2024tinyllama} ($32{,}000$ vocabulary) at sequence length $512$, using seed~$42$ and identical token order per compute tier; validation cross-entropy loss is measured on $99.94\text{M}$ held-out tokens. All models are trained with fused AdamW \citep{loshchilov2019adamw} ($\beta_1{=}0.9$, $\beta_2{=}0.95$, $\varepsilon{=}10^{-8}$), weight decay $0.1$ ($0.0$ on normalization and routing parameters), gradient-norm clipping at $1.0$, BF16 mixed precision with FP32 gradient reductions, linear warmup of $\max(500,\,2\%\text{ steps})$, and cosine decay to $0.05\times$ peak LR. Per-tier peak learning rates, global batch sizes, token budgets, and step counts are listed in \cref{tab:full_isoflops}, and full model dimensions appear in \cref{tab:model_specs}. In DeltaLoop, each core block uses $W_\delta \in \mathbb{R}^{H \times 2H}$ and a rank-$r_g{=}16$ gate bottleneck ($W_{\mathrm{down}} \in \mathbb{R}^{r_g \times (d + 2H)}$, $W_{\mathrm{up}} \in \mathbb{R}^{d \times r_g}$), adding $2 r_g d + 2 H(H + r_g) + 1$ parameters per core block ($0.05\%$--$0.12\%$ of total parameters and $\approx 0.2\%$ of training FLOPs).

\begin{table}[h]
\caption{Model specifications for the main $R{=}4$ IsoFLOPs experiments. Effective compute parameters $N_{\mathrm{eff}} = F/6$ reflect total non-embedding FLOPs per token across all $L_{\mathrm{exec}} = L_{\mathrm{pre}} + 4 L_{\mathrm{core}} + L_{\mathrm{coda}}$ executed blocks.}
\label{tab:model_specs}
\vskip 0.08in
\begin{center}
\begin{small}
\begin{tabular}{lccccccc}
\toprule
Model & Layout ($L_{\mathrm{pre}}+L_{\mathrm{core}}{\times}4+L_{\mathrm{coda}}$) & $L_{\mathrm{exec}}$ & $d_{\mathrm{model}}$ & $d_{\mathrm{ff}}$ & $H$ & Unique $N_{\mathrm{tot}}$ & Effective $N_{\mathrm{eff}}$ \\
\midrule
$58\text{M}$  & $2 + 4{\times}4 + 2$ & $20$ & $512$  & $1408$ & $8$  & $58.47\text{M}$   & $91.1\text{M}$ \\
$114\text{M}$ & $3 + 6{\times}4 + 3$ & $30$ & $640$  & $2304$ & $10$ & $113.72\text{M}$  & $222.0\text{M}$ \\
$203\text{M}$ & $3 + 6{\times}4 + 3$ & $30$ & $896$  & $3328$ & $14$ & $203.25\text{M}$  & $420.9\text{M}$ \\
$361\text{M}$ & $3 + 6{\times}4 + 3$ & $30$ & $1280$ & $4352$ & $20$ & $361.14\text{M}$  & $778.2\text{M}$ \\
$636\text{M}$ & $4 + 8{\times}4 + 4$ & $40$ & $1536$ & $5248$ & $24$ & $636.27\text{M}$  & $1{,}456.9\text{M}$ \\
$1.1\text{B}$ & $4 + 8{\times}4 + 4$ & $40$ & $2048$ & $7168$ & $32$ & $1{,}104.22\text{M}$ & $2{,}582.1\text{M}$ \\
\bottomrule
\end{tabular}
\end{small}
\end{center}
\end{table}

\begin{table}[h]
\caption{Complete IsoFLOPs validation loss matrix (sequence length $512$, seed $42$). Stars ($\star$) mark the compute-optimal model per method within each FLOPs tier; negative $\Delta$ indicates DeltaLoop outperforms the baseline.}
\label{tab:full_isoflops}
\vskip 0.08in
\begin{center}
\begin{footnotesize}
\setlength{\tabcolsep}{3.2pt}
\begin{tabular}{llccccccc}
\toprule
FLOPs & Model & Tokens ($D/N_{\mathrm{tot}}$) & Steps / GBS / LR & Loop ($\downarrow$) & Full AttnRes ($\downarrow$) & \textbf{DeltaLoop ($\downarrow$)} & $\Delta$ vs.\ Loop & $\Delta$ vs.\ Full \\
\midrule
$1{\times}10^{18}$ & $58\text{M}$  & $1.83\text{B}$ ($31.3$) & $111{,}669$ / $32$ / $4\text{e-}4$ & $3.1261$ & $3.0908^\star$ & $3.0649$ & $-0.0613$ & $-0.0260$ \\
$1{\times}10^{18}$ & $114\text{M}$ & $0.75\text{B}$ ($6.60$) & $45{,}822$ / $32$ / $4\text{e-}4$  & $3.0916^\star$ & $3.1462$ & $\mathbf{3.0554}^\star$ & $-0.0363$ & $-0.0909$ \\
$1{\times}10^{18}$ & $203\text{M}$ & $0.40\text{B}$ ($1.95$) & $24{,}168$ / $32$ / $4\text{e-}4$  & $3.1306$ & $3.3020$ & $3.1758$ & $+0.0452$ & $-0.1262$ \\
\midrule
$3{\times}10^{18}$ & $58\text{M}$  & $5.49\text{B}$ ($93.9$) & $167{,}504$ / $64$ / $4\text{e-}4$ & $2.9742$ & $2.9386$ & $2.9194$ & $-0.0548$ & $-0.0191$ \\
$3{\times}10^{18}$ & $114\text{M}$ & $2.25\text{B}$ ($19.8$) & $68{,}732$ / $64$ / $4\text{e-}4$  & $2.8867$ & $2.8541^\star$ & $\mathbf{2.8369}^\star$ & $-0.0498$ & $-0.0172$ \\
$3{\times}10^{18}$ & $203\text{M}$ & $1.19\text{B}$ ($5.84$) & $36{,}252$ / $64$ / $4\text{e-}4$  & $2.8806^\star$ & $2.9317$ & $2.8511$ & $-0.0295$ & $-0.0806$ \\
$3{\times}10^{18}$ & $361\text{M}$ & $0.64\text{B}$ ($1.78$) & $19{,}607$ / $64$ / $4\text{e-}4$  & $2.9316$ & $3.0806$ & $2.9095$ & $-0.0221$ & $-0.1711$ \\
\midrule
$1{\times}10^{19}$ & $114\text{M}$ & $7.51\text{B}$ ($66.0$) & $229{,}108$ / $64$ / $3\text{e-}4$ & $2.7541$ & $2.7024$ & $2.6906$ & $-0.0635$ & $-0.0118$ \\
$1{\times}10^{19}$ & $203\text{M}$ & $3.96\text{B}$ ($19.5$) & $120{,}841$ / $64$ / $3\text{e-}4$ & $2.7004^\star$ & $2.6739^\star$ & $\mathbf{2.6554}^\star$ & $-0.0449$ & $-0.0185$ \\
$1{\times}10^{19}$ & $361\text{M}$ & $2.14\text{B}$ ($5.93$) & $65{,}356$ / $64$ / $3\text{e-}4$  & $2.7018$ & $2.7400$ & $2.6625$ & $-0.0392$ & $-0.0775$ \\
$1{\times}10^{19}$ & $636\text{M}$ & $1.14\text{B}$ ($1.80$) & $34{,}912$ / $64$ / $3\text{e-}4$  & $2.7452$ & $2.8728$ & $2.7421$ & $-0.0031$ & $-0.1307$ \\
\midrule
$3{\times}10^{19}$ & $203\text{M}$ & $11.88\text{B}$ ($58.5$) & $181{,}262$ / $128$ / $3\text{e-}4$ & $2.5707$ & $2.5303$ & $2.5259$ & $-0.0448$ & $-0.0045$ \\
$3{\times}10^{19}$ & $361\text{M}$ & $6.42\text{B}$ ($17.8$)  & $98{,}034$ / $128$ / $3\text{e-}4$  & $2.5363^\star$ & $2.5079^\star$ & $\mathbf{2.4910}^\star$ & $-0.0452$ & $-0.0169$ \\
$3{\times}10^{19}$ & $636\text{M}$ & $3.43\text{B}$ ($5.39$)  & $52{,}369$ / $128$ / $3\text{e-}4$  & $2.5440$ & $2.6022$ & $2.5141$ & $-0.0300$ & $-0.0882$ \\
$3{\times}10^{19}$ & $1.1\text{B}$ & $1.94\text{B}$ ($1.75$)  & $29{,}547$ / $128$ / $3\text{e-}4$  & $2.5858$ & $2.7043$ & $2.5800$ & $-0.0058$ & $-0.1243$ \\
\midrule
$1{\times}10^{20}$ & $361\text{M}$ & $21.42\text{B}$ ($59.3$) & $163{,}390$ / $256$ / $2.5\text{e-}4$ & $2.4155$ & $2.3811$ & $2.3731$ & $-0.0424$ & $-0.0080$ \\
$1{\times}10^{20}$ & $636\text{M}$ & $11.44\text{B}$ ($18.0$) & $87{,}281$ / $256$ / $2.5\text{e-}4$  & $2.3887^\star$ & $2.3598^\star$ & $\mathbf{2.3469}^\star$ & $-0.0418$ & $-0.0129$ \\
$1{\times}10^{20}$ & $1.1\text{B}$ & $6.45\text{B}$ ($5.85$)  & $49{,}245$ / $256$ / $2.5\text{e-}4$  & $2.3966$ & $2.4287$ & $2.3573$ & $-0.0393$ & $-0.0714$ \\
\bottomrule
\end{tabular}
\end{footnotesize}
\end{center}
\end{table}

\begin{table}[ht]
\caption{Alternative scaling-law fits (top, $C_0{=}1{\times}10^{19}$) and Chinchilla quadratic optima $L(\log_{10} N) = a(\log_{10} N)^2 + b\log_{10} N + c$ (bottom). $\eta_{1{\times}10^{20}}$ is the compute multiplier at $1{\times}10^{20}$ FLOPs; $N_{\mathrm{opt}}(C)$ is fitted over $3{\times}10^{18}$--$1{\times}10^{20}$ FLOPs.}
\label{tab:scaling_fits}
\vskip 0.06in
\begin{center}
\begin{footnotesize}
\setlength{\tabcolsep}{3.4pt}
\resizebox{\textwidth}{!}{%
\begin{tabular}{llccccccc}
\toprule
Fit Family & Method & $E$ & $A$ & $\alpha$ & RMSE & $R^2$ & $\eta_{1{\times}10^{20}}$ vs.\ Loop & $\eta_{1{\times}10^{20}}$ vs.\ Full \\
\midrule
Joint Shared-$E$ (Observed Minima, & Standard Loop & $1.5044$ & $1.1868$ & $0.1262$ & $0.0050$ & $0.9996$ & $1.00\times$ & --- \\
\quad primary fit in \cref{eq:scaling_fit}) & Full AttnRes & $1.5044$ & $1.1620$ & $0.1333$ & $0.0080$ & $0.9990$ & $1.35\times$ ($1.34\times^\ast$) & $1.00\times$ \\
 & \textbf{DeltaLoop} & $1.5044$ & $1.1430$ & $0.1320$ & $0.0051$ & $0.9996$ & $\mathbf{1.50\times}$ ($1.51\times^\ast$) & $\mathbf{1.11\times}$ \\
\midrule
Joint Shared-$E$ (Parabolic Minima $L_{\mathrm{opt}}$) & Standard Loop & $1.4281$ & $1.2617$ & $0.1190$ & $0.0049$ & $0.9996$ & $1.00\times$ & --- \\
 & Full AttnRes & $1.4281$ & $1.2432$ & $0.1252$ & $0.0054$ & $0.9996$ & $1.28\times$ & $1.00\times$ \\
 & \textbf{DeltaLoop} & $1.4281$ & $1.2174$ & $0.1219$ & $0.0021$ & $0.9999$ & $\mathbf{1.43\times}$ & $\mathbf{1.11\times}$ \\
\midrule
Pure Power Law ($E \equiv 0$; \citealp{chen2026attnres}) & Standard Loop & $0$ & $2.7049$ & $0.0562$ & $0.0107$ & $0.9982$ & $1.00\times$ & --- \\
 & Full AttnRes & $0$ & $2.6817$ & $0.0586$ & $0.0168$ & $0.9957$ & $1.29\times$ & $1.00\times$ \\
 & \textbf{DeltaLoop} & $0$ & $2.6621$ & $0.0575$ & $0.0131$ & $0.9973$ & $\mathbf{1.40\times}$ & $\mathbf{1.09\times}$ \\
\midrule
Global Multiplier Law & Loop / Full / \textbf{Delta} & $1.4639$ & $1.2248$ & $0.1261$ & $0.0085$ & --- & $\mathbf{1.30\times}$ (all tiers) & $\mathbf{1.14\times}$ (all tiers) \\
\bottomrule
\end{tabular}}

\vskip 0.1in
\setlength{\tabcolsep}{4.0pt}
\resizebox{\textwidth}{!}{%
\begin{tabular}{lccccccccc}
\toprule
& \multicolumn{3}{c}{Standard Loop} & \multicolumn{3}{c}{Full AttnRes} & \multicolumn{3}{c}{\textbf{DeltaLoop}} \\
\cmidrule(lr){2-4} \cmidrule(lr){5-7} \cmidrule(lr){8-10}
FLOPs Tier & $N_{\mathrm{opt}}$ (M) & $L_{\mathrm{opt}}$ & Curv.\ $a$ & $N_{\mathrm{opt}}$ (M) & $L_{\mathrm{opt}}$ & Curv.\ $a$ & $N_{\mathrm{opt}}$ (M) & $L_{\mathrm{opt}}$ & Curv.\ $a$ \\
\midrule
$1{\times}10^{18}$          & $107.0$ & $3.0913$ & $0.51$ & $61.6^\ddagger$ & $3.0904$ & $0.79$ & $84.9$  & $\mathbf{3.0401}$ & $0.94$ \\
$3{\times}10^{18}$ & $164.7$ & $2.8753$ & $0.49$ & $113.1$ & $2.8645$ & $0.87$ & $148.0$ & $\mathbf{2.8357}$ & $0.51$ \\
$1{\times}10^{19}$          & $277.3$ & $2.6949$ & $0.39$ & $179.2$ & $2.6756$ & $0.66$ & $229.1$ & $\mathbf{2.6493}$ & $0.46$ \\
$3{\times}10^{19}$ & $438.5$ & $2.5348$ & $0.32$ & $275.5$ & $2.5160$ & $0.53$ & $386.2$ & $\mathbf{2.4924}$ & $0.42$ \\
$1{\times}10^{20}$          & $735.9$ & $2.3875$ & $0.29$ & $545.5$ & $2.3564$ & $0.77$ & $712.9$ & $\mathbf{2.3461}$ & $0.31$ \\
\midrule
Power law ($3{\times}10^{18}$--$1{\times}10^{20}$) & \multicolumn{3}{c}{$275.7\,(C/C_0)^{0.426}$ ($R^2{=}1.000$)} & \multicolumn{3}{c}{$184.1\,(C/C_0)^{0.444}$ ($R^2{=}0.989$)} & \multicolumn{3}{c}{$242.7\,(C/C_0)^{0.451}$ ($R^2{=}0.994$)} \\
\bottomrule
\end{tabular}}
\end{footnotesize}
\end{center}
\vskip -0.04in
\footnotesize{\hspace{0.5em}$^\ast$Observed $1{\times}10^{20}$ DeltaLoop validation loss ($2.3469$) inverted against fitted Standard Loop frontier ($1.510\times$); $^\ddagger$observed minimum lies on left boundary ($58\text{M}$).}
\end{table}

\begin{table}[ht]
\caption{Complete numerical results for the $361\text{M}$ stress tests in \cref{fig:block,fig:depth} at $3{\times}10^{19}$ FLOPs: block-level residual routing ($N{=}8$, $R{=}4$; Mid Loss at $50\%$ steps) and recurrence-depth scaling ($R \in \{3, 4, 8\}$).}
\label{tab:app_stress}
\vskip 0.08in
\begin{center}
\begin{footnotesize}
\setlength{\tabcolsep}{4pt}
\resizebox{\textwidth}{!}{%
\begin{tabular}{lccc@{\hspace{1.4em}}ccccc}
\toprule
\multicolumn{4}{c}{Block-Level Routing ($R{=}4$)} & \multicolumn{5}{c}{Recurrence-Depth Scaling ($R \in \{3, 4, 8\}$)} \\
\cmidrule(lr){1-4} \cmidrule(lr){5-9}
Method & Mid Loss & Final Loss ($\downarrow$) & $\Delta$ Loop & $R$ ($L_{\mathrm{exec}}$) & Tokens ($D/N_{\mathrm{eff}}$) & Loop & Full & \textbf{DeltaLoop} \\
\midrule
Standard Loop & $2.7094$ & $2.5363$ & $0.0000$ & $3$ ($24$) & $7.9\text{B}$ ($12.6$) & $2.5230$ & $2.4957$ & $\mathbf{2.4835}$ \\
Full AttnRes & $2.6789$ & $2.5079$ & $-0.0284$ & $4$ ($30$) & $6.4\text{B}$ ($8.3$) & $2.5363$ & $2.5079$ & $\mathbf{2.4910}$ \\
Block AttnRes ($N{=}8$) & $2.8284$ & $2.6324$ & $+0.0961$ & $8$ ($54$) & $3.7\text{B}$ ($2.7$) & $2.6003$ & $2.5797$ & $\mathbf{2.5473}$ \\
mHC ($n{=}4$) & $2.6647$ & $2.4991$ & $-0.0372$ & & & & & \\
\textbf{Block-DeltaLoop ($N{=}8$)} & $2.6679$ & $\mathbf{2.4983}$ & $\mathbf{-0.0379}$ & & & & & \\
\textbf{Full-DeltaLoop} & $2.6591$ & $\mathbf{2.4910}$ & $\mathbf{-0.0452}$ & & & & & \\
\bottomrule
\end{tabular}}
\end{footnotesize}
\end{center}
\end{table}

\clearpage
\begin{figure}[t]
\centering
\includegraphics[width=\textwidth]{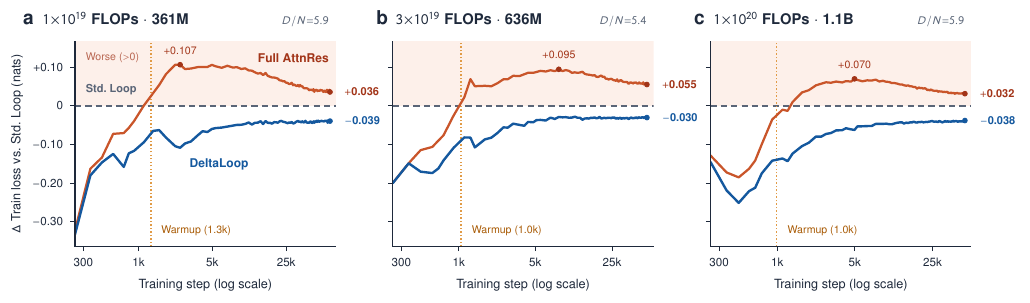}
\vskip -0.06in
\caption{Training loss relative to Standard Loop ($\Delta\text{Train Loss} < 0$ is better) at matched token-to-parameter ratios ($D/N_{\mathrm{tot}} \approx 5.4$--$5.9$) across $361\text{M}$ (\textbf{a}), $636\text{M}$ (\textbf{b}), and $1.1\text{B}$ (\textbf{c}). Right-margin labels show final-window gaps.}
\label{fig:app_dynamics}
\vskip -0.04in
\end{figure}

\paragraph{Training dynamics across compute tiers.}
\Cref{fig:app_dynamics} tracks the training loss difference relative to Standard Loop across three compute tiers at matched token-to-parameter ratios ($D/N_{\mathrm{tot}} \approx 5.4$--$5.9$): $361\text{M}$ at $1{\times}10^{19}$ FLOPs, $636\text{M}$ at $3{\times}10^{19}$ FLOPs, and $1.1\text{B}$ at $1{\times}10^{20}$ FLOPs. During early warmup, both Full AttnRes and DeltaLoop drop well below Standard Loop (by $0.19$--$0.33$ nats) because depth-wise read routing helps immediately while learning rates are small. As the learning rate reaches its peak at the end of warmup (steps $985$--$1{,}307$), the two trajectories split in the same way at every scale. Full AttnRes crosses above Standard Loop right around peak learning rate, climbs to a loss penalty of $+0.070$ to $+0.107$ nats, and remains worse than Standard Loop through the end of cosine decay ($+0.032$ to $+0.055$ nats). DeltaLoop avoids this post-warmup reversal and stays smoothly below Standard Loop throughout training, finishing $0.030$--$0.039$ nats ahead in all three runs.

\clearpage
\begin{table}[t]
\caption{Per-task and per-category DCLM \textsc{CORE} breakdown ($22$ benchmarks, chance-centered accuracy in \%, sequence length $512$) for the compute-optimal checkpoints summarized in \cref{tab:isoflops_envelope}. Shot counts appear in parentheses after each benchmark; bold marks the highest score per tier.}
\label{tab:core_breakdown}
\vskip 0.06in
\begin{center}
\begin{footnotesize}
\renewcommand{\arraystretch}{0.95}
\setlength{\tabcolsep}{3.6pt}
\resizebox{\textwidth}{!}{%
\begin{tabular}{lccc@{\hspace{1.1em}}ccc@{\hspace{1.1em}}ccc}
\toprule
& \multicolumn{3}{c}{$1{\times}10^{19}$ FLOPs ($203\text{M}$)} & \multicolumn{3}{c}{$3{\times}10^{19}$ FLOPs ($361\text{M}$)} & \multicolumn{3}{c}{$1{\times}10^{20}$ FLOPs ($636\text{M}$)} \\
\cmidrule(lr){2-4} \cmidrule(lr){5-7} \cmidrule(lr){8-10}
Benchmark (shots) & Loop & Full & \textbf{DeltaLoop} & Loop & Full & \textbf{DeltaLoop} & Loop & Full & \textbf{DeltaLoop} \\
\midrule
\multicolumn{10}{l}{\textit{Commonsense Reasoning ($8$ tasks)}} \\
HellaSwag ($0$) & $11.36$ & $12.54$ & $\mathbf{13.72}$ & $17.37$ & $19.43$ & $\mathbf{20.23}$ & $25.22$ & $27.65$ & $\mathbf{28.98}$ \\
HellaSwag ($10$) & $11.09$ & $12.08$ & $\mathbf{13.47}$ & $16.70$ & $19.05$ & $\mathbf{19.79}$ & $25.06$ & $27.90$ & $\mathbf{28.51}$ \\
ARC-Easy ($10$) & $32.83$ & $32.04$ & $\mathbf{34.06}$ & $40.35$ & $39.34$ & $\mathbf{40.80}$ & $46.52$ & $\mathbf{48.43}$ & $48.26$ \\
ARC-Challenge ($10$) & $\mathbf{1.59}$ & $-0.34$ & $-0.34$ & $3.64$ & $\mathbf{5.01}$ & $4.44$ & $8.30$ & $8.87$ & $\mathbf{9.33}$ \\
PIQA ($10$) & $26.22$ & $\mathbf{28.29}$ & $26.77$ & $30.36$ & $\mathbf{33.62}$ & $32.21$ & $36.89$ & $36.13$ & $\mathbf{37.76}$ \\
OpenBookQA ($0$) & $\mathbf{11.20}$ & $9.07$ & $10.93$ & $11.20$ & $11.73$ & $\mathbf{12.00}$ & $14.67$ & $\mathbf{15.73}$ & $13.33$ \\
CommonsenseQA ($10$) & $-18.25$ & $-13.32$ & $\mathbf{-12.49}$ & $-23.47$ & $\mathbf{-17.43}$ & $-21.68$ & $-32.93$ & $-33.21$ & $\mathbf{-31.29}$ \\
COPA ($0$) & $0.00$ & $4.00$ & $\mathbf{8.00}$ & $6.00$ & $10.00$ & $\mathbf{14.00}$ & $\mathbf{26.00}$ & $4.00$ & $18.00$ \\
\quad \textit{Category mean ($8$)} & $9.51$ & $10.55$ & $\mathbf{11.77}$ & $12.77$ & $15.09$ & $\mathbf{15.22}$ & $18.72$ & $16.94$ & $\mathbf{19.11}$ \\
\midrule
\multicolumn{10}{l}{\textit{Language Understanding ($4$ tasks)}} \\
LAMBADA ($0$) & $26.31$ & $29.73$ & $\mathbf{30.78}$ & $30.25$ & $\mathbf{33.57}$ & $33.48$ & $35.51$ & $39.06$ & $\mathbf{40.31}$ \\
Winograd ($0$) & $12.82$ & $16.48$ & $\mathbf{23.08}$ & $\mathbf{24.54}$ & $17.95$ & $14.29$ & $\mathbf{32.60}$ & $23.08$ & $30.40$ \\
WinoGrande ($0$) & $-0.39$ & $\mathbf{7.66}$ & $3.87$ & $\mathbf{5.45}$ & $4.50$ & $4.18$ & $7.02$ & $6.24$ & $\mathbf{8.45}$ \\
BB Language ID ($10$) & $-0.04$ & $\mathbf{0.33}$ & $-0.49$ & $-0.76$ & $\mathbf{0.43}$ & $0.19$ & $\mathbf{0.71}$ & $0.45$ & $0.33$ \\
\quad \textit{Category mean ($4$)} & $9.68$ & $13.55$ & $\mathbf{14.31}$ & $\mathbf{14.87}$ & $14.11$ & $13.03$ & $18.96$ & $17.21$ & $\mathbf{19.87}$ \\
\midrule
\multicolumn{10}{l}{\textit{Reading and World Knowledge ($5$ tasks)}} \\
BoolQ ($10$) & $-28.68$ & $\mathbf{-13.15}$ & $-14.76$ & $-37.78$ & $\mathbf{-2.37}$ & $-3.41$ & $-5.34$ & $\mathbf{-1.32}$ & $-10.49$ \\
SQuAD ($10$) & $3.97$ & $4.82$ & $\mathbf{7.79}$ & $5.99$ & $\mathbf{10.08}$ & $9.58$ & $12.46$ & $\mathbf{22.98}$ & $17.92$ \\
CoQA ($0$) & $9.07$ & $10.05$ & $\mathbf{10.45}$ & $12.30$ & $12.71$ & $\mathbf{13.65}$ & $14.69$ & $\mathbf{18.93}$ & $17.19$ \\
Jeopardy ($10$) & $2.39$ & $2.49$ & $\mathbf{2.95}$ & $3.12$ & $5.89$ & $\mathbf{6.15}$ & $9.39$ & $12.45$ & $\mathbf{15.10}$ \\
BB Wikidata QA ($10$) & $34.72$ & $38.68$ & $\mathbf{39.93}$ & $44.77$ & $47.61$ & $\mathbf{50.13}$ & $51.56$ & $\mathbf{54.86}$ & $54.36$ \\
\quad \textit{Category mean ($5$)} & $4.29$ & $8.58$ & $\mathbf{9.27}$ & $5.68$ & $14.78$ & $\mathbf{15.22}$ & $16.55$ & $\mathbf{21.58}$ & $18.81$ \\
\midrule
\multicolumn{10}{l}{\textit{Symbolic and Algorithmic ($5$ tasks)}} \\
AGIEval LSAT-AR ($3$) & $-7.25$ & $-4.35$ & $\mathbf{0.29}$ & $-4.35$ & $\mathbf{0.87}$ & $-4.93$ & $-3.19$ & $-6.09$ & $\mathbf{0.87}$ \\
BB Dyck Languages ($10$) & $\mathbf{6.40}$ & $5.00$ & $3.90$ & $5.10$ & $4.20$ & $\mathbf{18.80}$ & $4.60$ & $6.90$ & $\mathbf{14.30}$ \\
BB CS Algorithms ($10$) & $\mathbf{33.64}$ & $20.61$ & $23.79$ & $33.71$ & $17.12$ & $\mathbf{35.08}$ & $\mathbf{39.70}$ & $36.97$ & $36.89$ \\
BB Operators ($10$) & $20.48$ & $20.48$ & $\mathbf{22.86}$ & $\mathbf{23.81}$ & $23.33$ & $22.86$ & $\mathbf{22.86}$ & $20.95$ & $\mathbf{22.86}$ \\
BB Repeat Copy ($10$) & $0.00$ & $0.00$ & $0.00$ & $\mathbf{3.12}$ & $0.00$ & $0.00$ & $\mathbf{3.12}$ & $0.00$ & $0.00$ \\
\quad \textit{Category mean ($5$)} & $\mathbf{10.65}$ & $8.35$ & $10.17$ & $12.28$ & $9.10$ & $\mathbf{14.36}$ & $13.42$ & $11.75$ & $\mathbf{14.98}$ \\
\midrule
\textbf{CORE Mean ($22$ tasks)} & $8.61$ & $10.15$ & $\mathbf{11.30}$ & $11.43$ & $13.48$ & $\mathbf{14.63}$ & $17.06$ & $16.86$ & $\mathbf{18.24}$ \\
DeltaLoop wins (ties) & \multicolumn{3}{c}{$16/22$ ($1$) vs.\ Loop;\; $15/22$ ($2$) vs.\ Full} & \multicolumn{3}{c}{$17/22$ ($0$) vs.\ Loop;\; $10/22$ ($1$) vs.\ Full} & \multicolumn{3}{c}{$14/22$ ($1$) vs.\ Loop;\; $13/22$ ($1$) vs.\ Full} \\
\bottomrule
\end{tabular}}
\end{footnotesize}
\end{center}
\vskip -0.04in
\footnotesize{\hspace{0.5em}Chance-centered accuracy follows \citet{li2024dclm}: $(\mathrm{acc} - r)/(1 - r) \times 100$, where $r$ is each task's random-guessing baseline.}
\end{table}

\paragraph{Per-task and per-category downstream breakdown.}
\Cref{tab:core_breakdown} reports chance-centered accuracy across all $22$ DCLM \textsc{CORE} tasks and four capability categories for the compute-optimal models summarized in \cref{tab:isoflops_envelope}. DeltaLoop's downstream lead is broad rather than driven by a single outlier task. At $1{\times}10^{20}$ FLOPs ($636\text{M}$), DeltaLoop outperforms Standard Loop in all four capability categories ($+0.39$ percentage points in commonsense reasoning, $+0.91$ in language understanding, $+2.26$ in reading and world knowledge, and $+1.56$ in symbolic and algorithmic tasks) and wins on $14$ of $22$ individual benchmarks ($1$ tie), including large-sample benchmarks such as HellaSwag ($+3.76$ zero-shot, $+3.45$ $10$-shot), LAMBADA ($+4.80$), SQuAD ($+5.46$), Jeopardy ($+5.71$), and Dyck Languages ($+9.70$). Removing its single largest per-task gain (Dyck Languages) still leaves a $+0.77$-point net advantage over Standard Loop across the remaining $21$ tasks. By contrast, Full AttnRes falls below Standard Loop on symbolic and algorithmic tasks at every compute tier ($8.35\%$ vs.\ $10.65\%$ at $1{\times}10^{19}$, $9.10\%$ vs.\ $12.28\%$ at $3{\times}10^{19}$, and $11.75\%$ vs.\ $13.42\%$ at $1{\times}10^{20}$) and trails Standard Loop in three of four categories at $1{\times}10^{20}$ FLOPs despite higher reading/QA scores.

\clearpage
\section{Extended Mechanistic Diagnostics}
\label{app:mech}

\begin{table}[ht]
\caption{Core attention output cosine similarity (post-$W_O$, $3{\times}10^{19}$ FLOPs). \textit{Diff.\ Layers}: different physical layers; \textit{Same Block} / \textit{Adjacent}: all and adjacent round pairs of the same block; \textit{Cross-Doc}: cross-document alignment of the same block.}
\label{tab:ana_cosine}
\vskip 0.08in
\begin{center}
\begin{small}
\begin{tabular}{llcccc}
\toprule
Model & Method & Diff.\ Layers & Same Block & Adjacent & Cross-Doc \\
\midrule
$361\text{M}$ & Standard Loop & $0.177$ & $0.507$ & $0.637$ & $0.038$ \\
 & Full AttnRes & $0.144$ & $0.558$ & $0.659$ & $0.221$ \\
 & \textbf{DeltaLoop} & $0.119$ & $0.491$ & $0.633$ & $0.118$ \\
\midrule
$636\text{M}$ & Standard Loop & $0.131$ & $0.459$ & $0.562$ & $0.013$ \\
 & Full AttnRes & $0.264$ & $0.656$ & $0.696$ & $0.451$ \\
 & \textbf{DeltaLoop} & $0.098$ & $0.503$ & $0.604$ & $0.163$ \\
\bottomrule
\end{tabular}
\end{small}
\end{center}
\end{table}

\begin{table}[ht]
\caption{Cosine similarity inside DeltaLoop before ($c$) and after ($\tilde{u}$) write control ($3{\times}10^{19}$ FLOPs).}
\label{tab:internal_chain}
\vskip 0.08in
\begin{center}
\begin{small}
\begin{tabular}{lccccccc}
\toprule
& \multicolumn{3}{c}{$3{\times}10^{19}$, $361\text{M}$ (Same Block)} & \multicolumn{3}{c}{$3{\times}10^{19}$, $636\text{M}$ (Same Block)} & \\
\cmidrule(lr){2-4} \cmidrule(lr){5-7}
Probe Location & All Pairs & Adjacent & Cross-Doc & All Pairs & Adjacent & Cross-Doc & Diff.\ Layers \\
\midrule
Raw context ($c$) & $+0.539$ & $+0.695$ & $+0.140$ & $+0.498$ & $+0.632$ & $+0.180$ & $0.000$ \\
Controlled ($\tilde{u}$) & $+0.454$ & $+0.575$ & $+0.048$ & $+0.412$ & $+0.510$ & $+0.071$ & $0.000$ \\
\midrule
Direct reduction & $-0.085$ & $-0.120$ & $-66\%$ & $-0.086$ & $-0.122$ & $-61\%$ & --- \\
\bottomrule
\end{tabular}
\end{small}
\end{center}
\end{table}

\begin{table}[ht]
\caption{Complete $7$-metric depth-wise routing comparison on FineWeb-Edu validation ($3{\times}10^{19}$ FLOPs; $60$ sublayers at $361\text{M}$ and $80$ at $636\text{M}$). $\tilde{\pi}_{l\to i} \propto \alpha_{l\to i}\|v_i\|_2$ denotes norm-weighted effective contribution share.}
\label{tab:routing_full}
\vskip 0.08in
\begin{center}
\begin{footnotesize}
\setlength{\tabcolsep}{4pt}
\begin{tabular}{llccccccc}
\toprule
Model & Method & Attn CV & Max/Med (Max/Min) & Max Share & $>15\%$ Reads & $\exp(H(\tilde{\pi}))$ & Last-8 Share & Core $\alpha$ \\
\midrule
$361\text{M}$ & Full AttnRes & $0.824$ & $5.49\times$ ($7.6\times$) & $6.6\%$ & $40.4\%$ & $17.3$ & $56.7\%$ & $35.9\%$ \\
 & \textbf{DeltaLoop} & $\mathbf{0.280}$ & $\mathbf{1.88\times}$ ($\mathbf{3.3\times}$) & $\mathbf{4.9\%}$ & $\mathbf{29.8\%}$ & $\mathbf{17.8}$ & $57.7\%$ & $64.6\%$ \\
\midrule
$636\text{M}$ & Full AttnRes & $0.751$ & $4.91\times$ ($16.0\times$) & $17.3\%$ & $56.9\%$ & $16.9$ & $39.3\%$ & $31.7\%$ \\
 & \textbf{DeltaLoop} & $\mathbf{0.312}$ & $\mathbf{1.68\times}$ ($\mathbf{3.5\times}$) & $\mathbf{5.1\%}$ & $\mathbf{24.6\%}$ & $\mathbf{22.9}$ & $47.2\%$ & $67.6\%$ \\
\bottomrule
\end{tabular}
\end{footnotesize}
\end{center}
\end{table}

\clearpage
\begin{figure}[t]
\centering
\includegraphics[width=\textwidth]{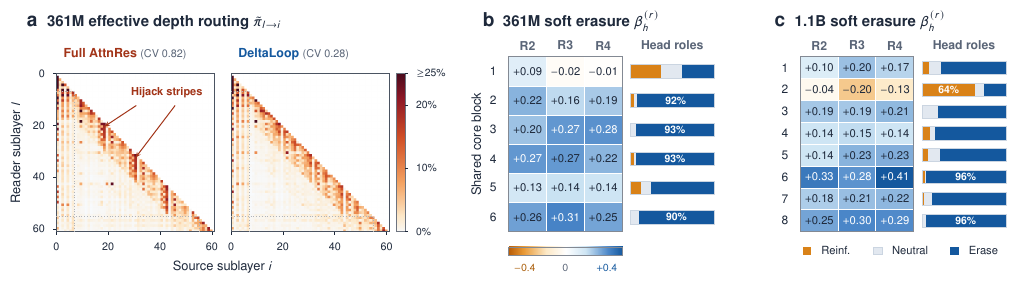}
\vskip -0.06in
\caption{Cross-scale probes at $3{\times}10^{19}$ FLOPs (complementing \cref{fig:mechanism}): $361\text{M}$ effective routing share $\tilde{\pi}_{l\to i} \propto \alpha_{l\to i}\|v_i\|_2$ (\textbf{a}), and learned soft erasure $\beta_h^{(r)}$ with head-role fractions ($\beta{<}-0.05$ reinforcing, $\beta{>}+0.05$ erasing) on $361\text{M}$ (\textbf{b}) and $1.1\text{B}$ (\textbf{c}).}
\label{fig:app_cross_scale}
\vskip -0.04in
\end{figure}

\paragraph{Cross-scale consistency of routing and soft erasure.}
To verify that the write-control behavior in \cref{fig:mechanism} is not specific to the $636\text{M}$ scale, \cref{fig:app_cross_scale} extends the routing and erasure probes to $361\text{M}$ and $1.1\text{B}$ at $3{\times}10^{19}$ FLOPs. At $361\text{M}$, where Full AttnRes has not yet collapsed in validation loss (\cref{tab:full_isoflops}), its norm-weighted routing map already displays periodic vertical hijack stripes repeating every $12$ sublayers (columns $18$, $30$, and $42$, corresponding to the same shared core block across passes; attention write CV $0.824$, \cref{tab:routing_full}). DeltaLoop lowers write-norm CV to $0.280$ and removes these periodic stripes (\cref{fig:app_cross_scale}a). The learned soft erasure weights $\beta_h^{(r)}$ also organize into the same depth profile across scales (\cref{fig:app_cross_scale}b--c): early core blocks preserve or reinforce overlapping directions (Block~$1$ at $361\text{M}$ stays near zero or slightly negative; Block~$2$ at $1.1\text{B}$ assigns $64\%$ of heads to reinforcement with mean $\beta_h^{(r)}$ down to $-0.20$), while middle and deeper core blocks apply positive erasure across most heads (up to $90\%$--$96\%$ in peak blocks, reaching $+0.41$ at $1.1\text{B}$).

\clearpage
\begin{table}[ht]
\caption{Core write amplitudes (post-$W_O$ Attention peak RMS / peak abs.\ and FFN RMS) and weight effective rank (Participation Ratio, PR\%) across matched models.}
\label{tab:ana_norm_rank}
\vskip 0.08in
\begin{center}
\begin{small}
\setlength{\tabcolsep}{6pt}
\begin{tabular}{llcccc}
\toprule
Tier & Method & Attn Peak RMS (Abs) & $W_O$ PR\% & FFN RMS & $W_2$ PR\% \\
\midrule
$1{\times}10^{19}$ ($361\text{M}$) & Standard Loop & $0.70$ ($26.7$) & $34.3\%$ & $0.46$ & $51.9\%$ \\
 & Full AttnRes & $5.35$ ($223$) & $18.7\%$ & $1.32$ & $55.8\%$ \\
 & \textbf{DeltaLoop} & $0.44$ ($22.3$) & $23.4\%$ & $1.12$ & $56.4\%$ \\
\midrule
$3{\times}10^{19}$ ($361\text{M}$) & Standard Loop & $0.51$ ($20.7$) & $35.9\%$ & $0.39$ & $52.8\%$ \\
 & Full AttnRes & $3.22$ ($354$) & $26.0\%$ & $0.76$ & $58.7\%$ \\
 & \textbf{DeltaLoop} & $0.40$ ($18.6$) & $29.0\%$ & $0.72$ & $59.8\%$ \\
\midrule
$3{\times}10^{19}$ ($636\text{M}$) & Standard Loop & $0.86$ ($18.3$) & $34.6\%$ & $0.53$ & $52.9\%$ \\
 & Full AttnRes & $8.69$ ($316$) & $13.7\%$ & $1.12$ & $57.2\%$ \\
 & \textbf{DeltaLoop} & $0.44$ ($45.4$) & $21.0\%$ & $1.23$ & $55.5\%$ \\
\midrule
$1{\times}10^{20}$ ($636\text{M}$) & Standard Loop & $0.56$ ($14.5$) & $36.1\%$ & $0.48$ & $53.6\%$ \\
 & Full AttnRes & $2.14$ ($482$) & $24.9\%$ & $0.71$ & $59.5\%$ \\
 & \textbf{DeltaLoop} & $0.42$ ($72.9$) & $29.0\%$ & $0.77$ & $60.0\%$ \\
\bottomrule
\end{tabular}
\end{small}
\end{center}
\end{table}

\begin{table}[ht]
\caption{Stage-wise Attention vs.\ SwiGLU FFN mechanistic comparison on FineWeb-Edu validation ($16{\times}512$ tokens, pass $R_4$, positions $t \ge 4$, $3{\times}10^{19}$ FLOPs). $p_0$: mean attention weight on position~$0$; \textit{Cross-Doc} and \textit{Act.\ PR\%}: cross-document cosine and activation effective rank along Attention ($v{=}W_V x \to c{=}Pv \to a{=}W_O c$) and FFN ($u{=}W_3 x \to z{=}\mathrm{SiLU}(W_1 x)\odot u \to f{=}W_2 z$); \textit{Align $v_1$}: cosine alignment of pre-$W_O$ / pre-$W_2$ inputs with the top right singular vector of $W_O$ / $W_2$; Core vs.\ non-looped Coda weight PR\%.}
\label{tab:attn_vs_ffn}
\vskip 0.06in
\begin{center}
\begin{footnotesize}
\setlength{\tabcolsep}{2.6pt}
\resizebox{\textwidth}{!}{%
\begin{tabular}{llcccccccc}
\toprule
Model & Method & $p_0$ & Attn Cross-Doc ($v{\to}c{\to}a$) & Attn Act.\ PR\% ($v{\to}c{\to}a$) & FFN Cross-Doc ($u{\to}z{\to}f$) & FFN Act.\ PR\% ($u{\to}z{\to}f$) & Align $v_1$ ($W_O / W_2$) & Core PR\% ($W_V / W_O / W_2$) & Coda $W_O$ \\
\midrule
$361\text{M}$ & Std.\ Loop & $0.203$ & $.025{\to}.044{\to}.097$ & $13.3{\to}11.0{\to}4.7$ & $.098{\to}.023{\to}.100$ & $6.2{\to}38.8{\to}7.0$ & $.072 / .044$ & $35.6 / 35.9 / 52.8$ & $29.5\%$ \\
 & Full AttnRes & $0.036$ & $.075{\to}.175{\to}.362$ & $7.9{\to}3.9{\to}1.0$ & $.070{\to}.036{\to}.140$ & $10.4{\to}20.7{\to}4.2$ & $.173 / .057$ & $26.6 / 26.0 / 58.7$ & $32.9\%$ \\
 & \textbf{DeltaLoop} & $0.010$ & $.103{\to}.244{\to}.300$ & $3.8{\to}1.8{\to}1.0$ & $.060{\to}.044{\to}.134$ & $9.7{\to}21.6{\to}5.4$ & $.137 / .055$ & $28.9 / 29.0 / 59.8$ & $29.1\%$ \\
\midrule
$636\text{M}$ & Std.\ Loop & $0.053$ & $.025{\to}.043{\to}.091$ & $13.7{\to}10.9{\to}4.9$ & $.080{\to}.021{\to}.118$ & $8.1{\to}43.7{\to}6.2$ & $.068 / .046$ & $33.2 / 34.6 / 52.9$ & $23.2\%$ \\
 & Full AttnRes & $0.041$ & $.216{\to}.339{\to}.602$ & $2.8{\to}1.7{\to}0.4$ & $.146{\to}.114{\to}.276$ & $3.2{\to}7.8{\to}1.3$ & $.169 / .063$ & $17.4 / 13.7 / 57.2$ & $33.2\%$ \\
 & \textbf{DeltaLoop} & $0.008$ & $.153{\to}.321{\to}.263$ & $3.1{\to}1.3{\to}1.3$ & $.068{\to}.032{\to}.139$ & $8.4{\to}29.0{\to}3.9$ & $.096 / .062$ & $21.6 / 21.0 / 55.5$ & $24.1\%$ \\
\midrule
$1.1\text{B}$ & Std.\ Loop & $0.036$ & $.027{\to}.043{\to}.095$ & $14.6{\to}11.6{\to}4.8$ & $.078{\to}.019{\to}.114$ & $8.3{\to}47.2{\to}7.0$ & $.064 / .038$ & $31.2 / 31.4 / 49.5$ & $16.5\%$ \\
 & Full AttnRes & $0.016$ & $.391{\to}.444{\to}.712$ & $1.4{\to}0.9{\to}0.3$ & $.133{\to}.105{\to}.348$ & $3.0{\to}8.4{\to}1.0$ & $.234 / .081$ & $13.9 / 9.7 / 46.7$ & $26.5\%$ \\
 & \textbf{DeltaLoop} & $0.007$ & $.210{\to}.334{\to}.292$ & $2.1{\to}1.3{\to}1.0$ & $.106{\to}.068{\to}.254$ & $5.7{\to}19.1{\to}1.9$ & $.082 / .068$ & $15.3 / 12.1 / 47.3$ & $23.5\%$ \\
\bottomrule
\end{tabular}}
\end{footnotesize}
\end{center}
\end{table}

\Cref{tab:attn_vs_ffn} explains why unconstrained selective routing collapses shared attention while sparing SwiGLU FFNs in the same block. First, position-$0$ attention sinks are ruled out because Full AttnRes places less attention mass on position~$0$ than Standard Loop at all three sizes ($0.016$--$0.041$ vs.\ $0.036$--$0.203$), yet non-initial tokens ($t \ge 4$) still collapse onto one static direction (cross-document cosine $0.602$--$0.712$, activation PR $0.3\%$--$0.4\%$ at $636\text{M}$--$1.1\text{B}$). Second, inside shared core attention ($v \to c \to a$), activation rank contracts and static drift amplifies while pre-$W_O$ inputs align with $W_O$'s top singular vector (up to $0.234$ at $1.1\text{B}$), pulling weight-tied $W_V$ and $W_O$ down together; non-looped final attention layers in the same models stay healthy ($26.5\%$--$33.2\%$). Third, inside SwiGLU FFNs, the multiplicative gate $z = \mathrm{SiLU}(W_1 x)\odot W_3 x$ expands activation rank ($2.0\times$--$2.8\times$ even under Full AttnRes) and suppresses drift before $W_2$; in addition, read-side routing assigns $4.1\times$--$5.0\times$ more raw weight to the token embedding $v_0$ for FFN readers ($14.2\%$--$25.9\%$) than for attention readers ($3.5\%$--$5.2\%$), so FFN inputs stay cleaner (cross-document cosine $0.07$--$0.18$ vs.\ $0.28$--$0.53$). DeltaLoop breaks the attention loop right before $W_O$ and cuts $W_O$ singular-vector alignment from $0.234$ to $0.082$ and post-$W_O$ static drift from $0.712$ to $0.292$ at $1.1\text{B}$.

\clearpage
\section{Runtime and Memory Efficiency}
\label{app:efficiency}

We benchmark training and inference throughput and peak GPU memory on a single NVIDIA H200 ($140\text{ GiB}$, CUDA~$12.8$, PyTorch~$2.12$, Triton~$3.7$; \citealp{ansel2024pytorch2,tillet2019triton}) using the default $361\text{M}$ looped model ($L_{\mathrm{exec}}{=}30$). All six architectures share the same per-layer \texttt{torch.compile} BF16 backbone with causal SDPA and use standard fused Triton kernels for their routing and write-control operators: two-phase Triton depth-routing kernels for Full AttnRes and Block AttnRes ($N{=}8$) \citep{chen2026attnres}, official Liger-Kernel fused Triton kernels \citep{hsu2025liger} for $4$-stream mHC \citep{xie2025mhc} ($20$-step Sinkhorn; \citealp{sinkhorn1967concerning}), and a fused Triton kernel for DeltaLoop's pre-$W_O$ write control. We report the median of $30$ timed steps after $8$ warmup steps (training covers forward, cross-entropy loss, and backward without optimizer states; inference runs under \texttt{torch.inference\_mode}).

\begin{table}[ht]
\caption{Single-H200 throughput and peak memory on the default $361\text{M}$ looped model across three regimes: standard pre-training without activation checkpointing ($L{=}512, B{=}64$; plotted in \cref{fig:efficiency}), $L{=}512, B{=}64$ with activation checkpointing, and $4\text{K}$ context ($L{=}4096, B{=}4$) with activation checkpointing. $\Delta$Params is relative to Standard Loop; throughput ratios are shown relative to Standard Loop / Full AttnRes.}
\label{tab:h200_efficiency}
\vskip 0.08in
\begin{center}
\begin{footnotesize}
\setlength{\tabcolsep}{3.0pt}
\resizebox{\textwidth}{!}{%
\begin{tabular}{llcccccc}
\toprule
Regime & Method & $\Delta$Params & Train tok/s ($\times$Loop / $\times$Full) & Train ms & Train Mem & Eval tok/s ($\times$Loop / $\times$Full) & Eval Mem \\
\midrule
$L{=}512, B{=}64$ & Standard Loop & $0$ & $97{,}173$ ($1.00\times$ / $1.68\times$) & $337.21$ & $64.39\text{ GiB}$ & $291{,}482$ ($1.00\times$ / $1.63\times$) & $3.70\text{ GiB}$ \\
No checkpointing & Full AttnRes & $+0.03\%$ & $57{,}886$ ($0.60\times$ / $1.00\times$) & $566.08$ & $73.84\text{ GiB}$ & $178{,}295$ ($0.61\times$ / $1.00\times$) & $13.62\text{ GiB}$ \\
(Fig.~\ref{fig:efficiency}) & \textbf{Full-DeltaLoop} & $+0.10\%$ & $56{,}337$ ($0.58\times$ / $0.97\times$) & $581.64$ & $76.30\text{ GiB}$ & $174{,}283$ ($0.60\times$ / $0.98\times$) & $14.19\text{ GiB}$ \\
 & Block AttnRes ($N{=}8$) & $+0.03\%$ & $87{,}993$ ($0.91\times$ / $1.52\times$) & $372.39$ & $68.67\text{ GiB}$ & $280{,}511$ ($0.96\times$ / $1.57\times$) & $5.65\text{ GiB}$ \\
 & \textbf{Block-DeltaLoop ($N{=}8$)} & $+0.10\%$ & $84{,}284$ ($0.87\times$ / $1.46\times$) & $388.78$ & $71.14\text{ GiB}$ & $272{,}838$ ($0.94\times$ / $1.53\times$) & $6.22\text{ GiB}$ \\
 & mHC ($n{=}4$) & $+0.82\%$ & $54{,}379$ ($0.56\times$ / $0.94\times$) & $602.58$ & $85.79\text{ GiB}$ & $194{,}977$ ($0.67\times$ / $1.09\times$) & $4.02\text{ GiB}$ \\
\midrule
$L{=}512, B{=}64$ & Standard Loop & $0$ & $73{,}775$ ($1.00\times$ / $1.74\times$) & $444.16$ & $16.67\text{ GiB}$ & \multicolumn{2}{c}{\textit{(identical to $L{=}512, B{=}64$ Eval above)$^\ast$}} \\
Act.\ checkpointing & Full AttnRes & $+0.03\%$ & $42{,}378$ ($0.57\times$ / $1.00\times$) & $773.23$ & $25.55\text{ GiB}$ & & \\
 & \textbf{Full-DeltaLoop} & $+0.10\%$ & $41{,}247$ ($0.56\times$ / $0.97\times$) & $794.43$ & $27.50\text{ GiB}$ & & \\
 & Block AttnRes ($N{=}8$)$^\dagger$ & $+0.03\%$ & $67{,}612$ ($0.92\times$ / $1.60\times$) & $484.65$ & $15.97\text{ GiB}$ & & \\
 & \textbf{Block-DeltaLoop ($N{=}8$)} & $+0.10\%$ & $64{,}755$ ($0.88\times$ / $1.53\times$) & $506.03$ & $17.63\text{ GiB}$ & & \\
 & mHC ($n{=}4$) & $+0.82\%$ & $42{,}849$ ($0.58\times$ / $1.01\times$) & $764.73$ & $17.85\text{ GiB}$ & & \\
\midrule
$L{=}4096, B{=}4$ & Standard Loop & $0$ & $59{,}350$ ($1.00\times$ / $1.60\times$) & $276.06$ & $9.10\text{ GiB}$ & $242{,}515$ ($1.00\times$ / $1.55\times$) & $2.62\text{ GiB}$ \\
Act.\ checkpointing & Full AttnRes & $+0.03\%$ & $37{,}104$ ($0.63\times$ / $1.00\times$) & $441.57$ & $13.75\text{ GiB}$ & $156{,}740$ ($0.65\times$ / $1.00\times$) & $7.58\text{ GiB}$ \\
 & \textbf{Full-DeltaLoop} & $+0.10\%$ & $36{,}122$ ($0.61\times$ / $0.97\times$) & $453.57$ & $14.73\text{ GiB}$ & $153{,}482$ ($0.63\times$ / $0.98\times$) & $7.87\text{ GiB}$ \\
 & Block AttnRes ($N{=}8$)$^\dagger$ & $+0.03\%$ & $54{,}796$ ($0.92\times$ / $1.48\times$) & $299.00$ & $8.75\text{ GiB}$ & $234{,}556$ ($0.97\times$ / $1.50\times$) & $3.59\text{ GiB}$ \\
 & \textbf{Block-DeltaLoop ($N{=}8$)} & $+0.10\%$ & $53{,}043$ ($0.89\times$ / $1.43\times$) & $308.88$ & $9.59\text{ GiB}$ & $227{,}176$ ($0.94\times$ / $1.45\times$) & $3.89\text{ GiB}$ \\
 & mHC ($n{=}4$) & $+0.82\%$ & $37{,}129$ ($0.63\times$ / $1.00\times$) & $441.27$ & $9.85\text{ GiB}$ & $167{,}539$ ($0.69\times$ / $1.07\times$) & $2.78\text{ GiB}$ \\
\bottomrule
\end{tabular}}
\end{footnotesize}
\end{center}
\vskip -0.04in
\footnotesize{\hspace{0.5em}$^\ast$Activation checkpointing is inactive under \texttt{torch.inference\_mode}, so $L{=}512, B{=}64$ inference is identical across both $L{=}512$ regimes. $^\dagger$Under activation checkpointing, chunk-boundary buffer reuse gives Block AttnRes slightly lower peak training memory than Standard Loop.}
\end{table}

\Cref{tab:h200_efficiency} shows two consistent patterns across sequence lengths and memory regimes:
\begin{itemize}
  \item \textbf{Write control adds uniform, minimal overhead.} Across all three regimes, Full-DeltaLoop increases training step time by exactly $2.7\%$ over Full AttnRes ($2.1\%$--$2.3\%$ at inference), and Block-DeltaLoop adds $3.3\%$--$4.4\%$ in training ($2.8\%$--$3.2\%$ at inference) over Block AttnRes.
  \item \textbf{Block-DeltaLoop preserves block-routing efficiency across standard and memory-constrained regimes.} In standard pre-training ($L{=}512$, no checkpointing), Block-DeltaLoop runs $1.46\times$ faster than Full AttnRes and $1.55\times$ faster than $4$-stream mHC ($1.53\times$ and $1.40\times$ at inference), while cutting peak training memory by $17.1\%$ vs.\ mHC ($71.14$ vs.\ $85.79\text{ GiB}$) and inference memory by $54.3\%$ vs.\ Full AttnRes ($6.22$ vs.\ $13.62\text{ GiB}$). Under activation checkpointing at $L{=}512$ and $L{=}4096$, where residual caching dominates memory, Block-DeltaLoop reduces training memory by $30.3\%$--$31.0\%$ relative to Full AttnRes ($17.63$ vs.\ $25.55\text{ GiB}$ at $L{=}512$; $9.59$ vs.\ $13.75\text{ GiB}$ at $4\text{K}$), stays below mHC in training memory, and maintains $88\%$--$89\%$ of Standard Loop's training throughput ($94\%$ at inference).
\end{itemize}

\end{document}